\documentclass{article}
\PassOptionsToPackage{numbers,sort&compress}{natbib}
\usepackage{textpredopt}
\usepackage[utf8]{inputenc}
\usepackage{amsmath,amssymb,amsfonts}
\usepackage{graphicx,booktabs,tabularx,array}
\usepackage{multirow,colortbl,xspace}
\usepackage{xcolor,microtype,url}
\usepackage{enumitem}
\usepackage{placeins,needspace}
\usepackage{adjustbox}
\usepackage{etoolbox}
\usepackage{hyperref}
\definecolor{paperlinkblue}{HTML}{000080}
\hypersetup{colorlinks=true,allcolors=paperlinkblue,allbordercolors=paperlinkblue,pdflinkmargin=0pt}
\AddToHook{begindocument/end}{\hypersetup{pdfborder={0 0 1},pdfborderstyle={/S/U/W 0.3}}}
\makeatletter
\patchcmd{\Hy@StartlinkName}{\pdfstartlink}{\pdfstartlink depth 1.5pt}{}{\PackageError{paper_setup}{Cannot set internal-link underline depth}{Compile with pdfLaTeX and check the hyperref driver.}}
\patchcmd{\hyper@linkurl}{\pdfstartlink}{\pdfstartlink depth 1.5pt}{}{\PackageError{paper_setup}{Cannot set URL underline depth}{Compile with pdfLaTeX and check the hyperref driver.}}
\makeatother
\usepackage[capitalise,nameinlink,noabbrev]{cleveref}
\crefname{figure}{Figure}{Figures}
\crefname{table}{Table}{Tables}
\crefname{section}{Section}{Sections}
\crefname{subsection}{Section}{Sections}
\crefname{subsubsection}{Section}{Sections}
\crefname{appendix}{Appendix}{Appendices}
\crefname{equation}{Equation}{Equations}
\AddToHook{cmd/appendix/after}{\crefalias{section}{appendix}\crefalias{subsection}{appendix}\crefalias{subsubsection}{appendix}}
\usepackage{amsmath,amsfonts,bm}

\def\eqref#1{equation~\ref{#1}}

\def\1{\bm{1}}

\DeclareMathAlphabet{\mathsfit}{\encodingdefault}{\sfdefault}{m}{sl}
\SetMathAlphabet{\mathsfit}{bold}{\encodingdefault}{\sfdefault}{bx}{n}

\DeclareMathOperator*{\argmin}{arg\,min}

\definecolor{worseD}{RGB}{248,214,206}

\newcommand{\bench}{\textsc{TextPredOpt}\xspace}

\newcommand{\pinball}{\mathcal{L}_{\mathrm{PB}}}
\newcolumntype{Y}{>{\raggedright\arraybackslash}X}

\title{TextPredOpt: A Testbed for LLM Predict-then-Optimize with Textual Information}
\authors{Tinghan Ye$^{*}$, Pascal Van Hentenryck}
\affiliations{H. Milton Stewart School of Industrial and Systems Engineering, Georgia Institute of Technology}
\contactemail{joe.ye@gatech.edu}
\date{November 2026}

\begin{document}
\maketitle

\begin{abstract}
Predict-then-optimize maps a forecast to a decision, and the
lowest prediction loss does not always yield the lowest decision cost. Much
decision-relevant context arrives as text, such as news, customer reviews, and
vulnerability reports. Embedding models and LLMs convert this text into features
or direct forecasts. Text-aware forecasting benchmarks evaluate the forecast
itself, so they cannot show whether text improves the decision made from it.
This paper introduces \bench, a testbed that closes this gap by evaluating both
the forecast and the decision. \bench pairs five decision tasks with fixed
optimizers and an evaluator of prediction loss and regret, and its synthetic
task has a known ground-truth extraction. The evaluation compares TF--IDF, two sentence embeddings, and four
LLMs as feature extractors under linear and boosted-tree predictors, and the
four LLMs as direct forecasters. On the synthetic task, the LLM-extracted fields lower regret by 8\% to 24\%
under boosted trees, against 26\% for the ground-truth extraction, and raise it
by 3\% to 6\% under a linear predictor. On the real-data tasks, no text
representation or LLM extraction significantly lowers regret. Under the linear
predictor, nearly every text method lowers mean regret on vulnerability
patching, by up to 16\%, and extraction with three of the four LLMs lowers it on
retail assortment by 6\% to 14\%. There, the two sentence embeddings lower
prediction loss yet raise regret by 22\% and 61\%. Including
the optimization structure in the extraction prompt brings no consistent gain, and zero-shot
direct forecasts generally raise regret above the no-text baseline of either predictor. These results motivate training text
representations and LLM forecasters directly on decision cost, and \bench provides
the decision tasks, data pipelines, and evaluation code for developing and comparing them.
\end{abstract}

\begin{figure}[!ht]
\centering
\includegraphics[width=\linewidth]{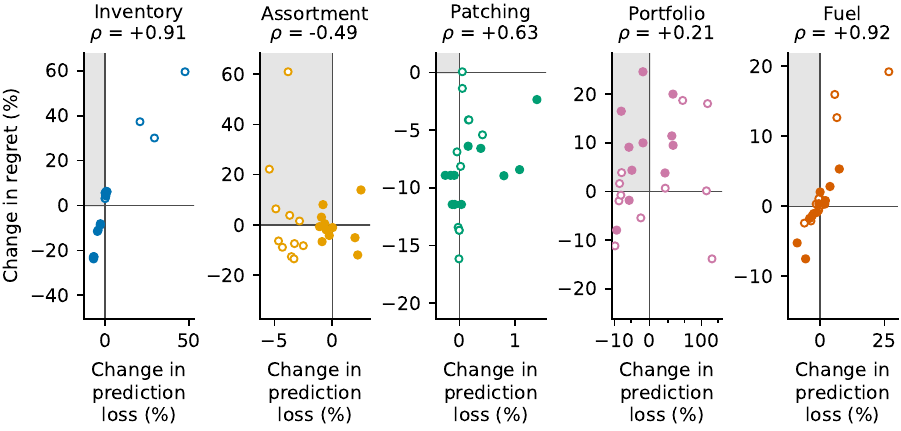}
\caption{Percent change in prediction loss and regret from the no-text baseline of the same predictor for each text-feature method on each task (hollow: linear predictor, filled: boosted trees). The shaded region marks lower loss with higher regret, and $\rho$ is the Spearman correlation across the linear-predictor points. The Stock Portfolio loss axis is logarithmic beyond $\pm1\%$.}
\label{fig:headline}
\end{figure}

\section{Introduction}

Many operational decisions follow the predict-then-optimize paradigm of
contextual optimization~\citep{bertsimas2020predictive,sadana2025survey}:
observe covariates, forecast an uncertain quantity, and solve an optimization
problem using that forecast. A retailer forecasts demand to set order
quantities or select an assortment, and an investor forecasts returns to
allocate a portfolio. Standard pipelines rely on structured covariates such as
past demand, prices, and calendar effects. In practice, however, relevant
context often arrives as unstructured text, including market briefs, product
reviews, and social media posts about a stock. Such text can carry information absent from the structured covariates: a brief can announce a promotion that sales
history cannot show, and reviews can report a defect before it appears in sales. A
standard predictor cannot ingest this text directly.

To use unstructured text, a pipeline first converts it into covariates via
TF--IDF (word counts weighted by inverse document frequency), sentence
embeddings (numeric vectors from a pretrained text model), or large
language models (LLMs) that read a document and populate a short list of
predefined numeric or categorical fields (a schema). Alternatively, an LLM
reads the text and covariates and forecasts the outcome directly. LLMs read
unstructured text well, which makes both approaches
attractive~\citep{williams2025context,zhai2026dfrl}. Text-aware forecasting
benchmarks compare such methods by forecast accuracy, and the downstream
predictors are trained to minimize predictive loss. Yet the decision maker's cost depends on
the resulting action rather than the forecast alone.

The decision-focused learning literature identifies several reasons why lower
prediction loss need not yield lower decision cost. Error costs are often
asymmetric: when the order equals the point forecast and a unit short costs ten
times as much as a unit left over, a forecast 20 units too low costs ten times
as much as one 20 units too high, although both have the same squared
error~\citep{donti2017task}. A predictor trained on a per-target loss can also
miss statistics the optimizer needs, such as dependence among
targets~\citep{cameron2022perils}. The optimizer also often uses only part of
the forecast, so sharpening a quantile the decision never uses lowers
prediction loss without changing the decision. Discrete decisions, such as
choosing products or vulnerabilities, change only when a forecast crosses a
decision boundary, and bounds on expected regret depend on how often the best
action and its closest competitor have nearly equal expected
costs~\citep{hu2022fast}. Finally, a misspecified predictor must trade some
errors against others, and training on prediction loss makes that trade-off
without regard to decision cost, whereas training the same model class on
decision cost can yield better decisions~\citep{elmachtoub2023estimate}.

Figure~\ref{fig:headline} illustrates this gap across the five tasks studied in
this paper. Across the eleven text-feature methods (three text representations and eight LLM extractions, each feeding a trained predictor), changes in prediction loss and regret are strongly
rank-correlated on Inventory Planning and Fuel Purchase Timing, but not on the
other three tasks. On Retail Assortment, both embedding models under the linear
predictor lower prediction loss while raising regret. Because text-aware forecasting
benchmarks~\citep{liu2024timemmd,williams2025context} evaluate only forecasts,
they cannot detect this discrepancy. This paper measures when adding features
derived from text to a structured-covariate baseline lowers the cost of the
resulting decisions, with the predictor class, tuning rule, and optimizer held
fixed.

\paragraph{The testbed.}
This paper introduces \bench, a testbed with four components: five decision tasks, a
fixed optimizer for each task, an evaluator, and an evaluation protocol. The
tasks span a synthetic capacitated newsvendor problem (Inventory Planning),
Fuel Purchase Timing, Retail Assortment, Patch Prioritization (vulnerability
patching under a budget), and Stock Portfolio (portfolio allocation). Because
the tasks differ in which part of the forecast the optimizer uses
(Table~\ref{tab:tasks}), a text method that improves one decision need not
improve another.

Across these tasks, text enters the forecast in one of three ways. A \emph{text-feature} method converts text into covariates for a trained predictor
using TF--IDF, a pretrained embedding model, or an LLM that extracts predefined
fields. Each LLM extractor fills a schema designed with the decision in view,
under two prompts. Pred asks for the fields alone, and Dec also states the
optimization problem: its decision variables, objective, and constraints. A \emph{direct} method
(Direct) queries an LLM for the forecast itself. The four evaluated direct forecasts are
zero-shot, using no training data, and an invalid reply falls back to the
trained No-text forecast.

Within each task and predictor, every text-feature method uses the structured
covariates of its no-text baseline, every text method reads the same document
window, and every forecast passes through the same optimizer. The evaluator reports two metrics as
paired changes relative to a no-text baseline that uses only structured
covariates (Figure~\ref{fig:pipeline}): prediction loss, which compares the
forecast against the realized outcome, and regret, which measures the realized
cost of the method's decision minus the cost of a reference decision in the
task's own units.

On real data, a method that fails to lower regret leaves open whether the text lacked the information, the method lost it, or a better forecast left the decision unchanged. Synthetic Inventory Planning controls what the documents contain and shows what two predictor classes do with the same informative fields, comparing regret under linear and boosted predictors across LLM extractions and a ground-truth extraction that a rule-based
parser reads from the generator's sentence templates.

\paragraph{Research questions.}
The evaluation addresses five research questions: (1)~whether text lowers
regret relative to the no-text baseline, (2)~whether lower prediction loss
corresponds to lower regret, (3)~whether describing the optimization structure to the
extractor helps, (4)~whether an LLM can forecast directly in place of a trained
predictor, and (5)~when text carries decision-relevant information, what determines
whether it lowers regret.

\paragraph{Findings.}
The evaluation yields five lessons. On synthetic Inventory Planning,
where the text carries known decision-relevant information, the predictor
determines whether that information lowers or raises regret. Boosted trees turn
the fields extracted by Gemma-31B and GPT-6-Luna, the two most accurate
extractors, into regret reductions close to those from the ground-truth
extraction. Under a linear predictor, the same fields and even the ground-truth
extraction raise regret, consistent with an additive model that cannot confine
category-specific fields to the right products.

On the real-data tasks, text lowers mean regret on some decisions by
modest margins. Under the linear predictor, nearly every text
method lowers mean regret on Patch Prioritization, and features from Gemma-E4B,
Gemma-31B, and GPT-6-Luna lower it on Retail Assortment. On Fuel Purchase
Timing, the two sentence embeddings raise mean regret under the linear
predictor and lower it under boosted trees, and on Stock Portfolio most text methods
raise mean regret under boosted trees. None of the tested
reductions on the real-data tasks is statistically significant. Across tasks, the largest
increases come from TF--IDF and sentence embeddings on Inventory Planning,
Retail Assortment, and Fuel Purchase Timing under the linear predictor, while
compact LLM fields raise regret by less or lower it. The predictor class matters here too:
on Retail Assortment, the boosted no-text baseline has lower
regret than every linear text method.

Prediction loss can also rank methods differently from regret. The two
metrics agree closely on Inventory Planning and Fuel Purchase Timing and
moderately on Patch Prioritization. On Retail Assortment, every linear text
method lowers prediction loss, but only some lower regret. In addition, describing the optimization problem in the extraction
prompt brings no consistent gain. Finally, zero-shot direct LLM forecasts
generally raise regret above the no-text baseline of either predictor.
Together, these results point to training text representations and LLM
forecasters directly on decision cost.

\paragraph{Contributions.}
This paper makes three contributions.
\begin{itemize}
    \item \emph{A testbed.} \bench provides a systematic testbed for predict-then-optimize with textual information. Each task pairs a fixed optimizer, a regret evaluator, and a no-text baseline, so any text-feature or direct method is evaluated by its paired change in prediction loss and regret.
    \item \emph{Five domains.} The testbed spans five domains: inventory planning, fuel purchase timing, retail assortment, vulnerability patching, and stock portfolio allocation. Each task documents when its inputs become available and the limits of its data sources.
    \item \emph{LLMs and embeddings.} Four LLMs (three Gemma~4 models with publicly released weights and the commercial GPT-6-Luna), each evaluated as a feature extractor under two prompts and as a direct forecaster, are compared with TF--IDF and two pretrained sentence embeddings under linear and boosted predictors.
\end{itemize}

\section{Related work}

\paragraph{Contextual optimization and decision-focused learning.}
Contextual optimization chooses decisions from covariates observed before
uncertainty resolves~\citep{bertsimas2020predictive,ban2019bigdata,sadana2025survey}.
In predict-then-optimize, a model estimates uncertain parameters from covariates
and an optimizer solves the problem with those estimates. Decision-focused
learning instead trains the predictor through the optimizer, either by
differentiating through it or by using surrogate losses that track
regret~\citep{donti2017task,elmachtoub2022smart,wilder2019melding,mandi2022decision}.
\citet{mandi2024dfl} survey these methods and compare them empirically, and
PyEPO~\citep{tang2024pyepo} provides a library of predict-then-optimize problems
and training methods.

Theory characterizes when training on a predictive loss suffices.
For smooth continuous optimization problems with a well-specified model, the
limiting distribution of regret scaled by the sample size is stochastically no
larger under estimate-then-optimize with maximum-likelihood estimation than under integrated training. Under misspecification, the limiting regret of
integrated training is no larger than that of estimate-then-optimize~\citep{elmachtoub2023estimate}. Plug-in estimation attains fast
regret rates under margin conditions~\citep{hu2022fast}. Under conditions on the
prediction loss and the feasible region, excess prediction risk bounds excess
decision risk~\citep{honguyen2022risk}. The SPO loss is the regret of the
decision induced by a predicted cost vector, and SPO+ is its convex
surrogate~\citep{elmachtoub2022smart}. Excess SPO+ risk bounds excess SPO risk
for classes of conditional cost distributions, at a rate that depends on the
feasible region~\citep{liu2021risk}, and the SPO loss itself has
generalization bounds~\citep{elbalghiti2023generalization}.

Forecasts that are accurate on the statistics measured by a loss can still miss
the statistics used by the objective~\citep{cameron2022perils}. In these
comparisons, text appears at most as precomputed bag-of-words features, as in the
matching task of \citet{mandi2024dfl}. \bench compares alternative
representations of the same documents, from TF--IDF and frozen embeddings to
LLM-extracted fields, against a structured-only baseline by the realized cost
of the decisions they produce.

Recent work combines decision-focused learning with LLMs.
\citet{hwang2025dinn} encode textual asset and macroeconomic statistics with a
frozen LLM, pass the resulting forecasts through a differentiable portfolio
optimization layer, and train end to end on a weighted sum (0.4 and 0.6 by default) of return mean squared error and the
absolute gap between the objective values of the predicted and reference
portfolios, outperforming deep time-series forecasting baselines on Dow~30
stocks and 50 S\&P~100 constituents.

Concurrent work by \citet{zhai2026dfrl} applies decision-focused
learning to LLM post-training through decision-focused reinforcement learning,
using negative regret as the reward to train a model to predict optimization parameters. On an inventory task with product descriptions, this approach lowers
regret relative to supervised fine-tuning and forecasting baselines. While
that work trains a direct forecaster for the decision, \bench evaluates text
representations, trained predictors, and direct forecasts by the decisions they
produce, and examines how predictor flexibility and problem structure shape the
gap between prediction loss and regret. A model trained with decision-focused
reinforcement learning enters \bench as a direct method.

Three studies evaluate text or LLMs on operational decisions. \citet{tian2023endtoend}
train an end-to-end newsvendor model that reads customer reviews, and
InventoryBench~\citep{baek2026aiagents} evaluates LLM agents and operations research
algorithms on multi-period inventory control, including a method in which an LLM
estimates demand and lead time for a capped base-stock policy. LLM-SAA~\citep{baek2026llmsaa}
solves assortment, pricing, and newsvendor problems by sample average
approximation over LLM-generated outcome distributions, and in its assortment
experiment a random baseline has the smallest Wasserstein distance yet worse
decisions than the LLM-generated distributions. \bench
compares text representations, LLM extractions, and predictor classes on the same
documents across five tasks, including a synthetic task
whose ground-truth extraction is known.

\paragraph{Text as covariates.}
Outside optimization, economics and finance treat text as data for
prediction~\citep{gentzkow2019text}, including news and social posts for stock
returns~\citep{xu2018stock,lopezlira2023chatgpt}. Standard pipelines convert
documents into covariates using TF--IDF constructed from training text or
pretrained sentence embeddings. General-purpose embeddings organize texts by
semantic similarity, which can differ from the property a downstream task
requires~\citep{blair2026embeddings}. LLMs also read documents to extract labels
or fields~\citep{ziems2024css} or propose features for a tabular
predictor~\citep{hollmann2023caafe}. These extraction methods are usually evaluated by
prediction or annotation accuracy, and \bench evaluates them by the regret
of the resulting decisions.

\paragraph{LLMs as forecasters.}
Beyond producing covariates, LLMs also serve as forecasters. Prompted without training, they predict numeric series by encoding values as text~\citep{gruver2023llmtime}. Other forecasters train components around the LLM. Time-LLM reprograms series patches into the input space of a frozen LLM and trains a projection from its outputs to forecasts~\citep{jin2024timellm}, and ChatTime adds value tokens to the model's vocabulary and trains the model on them~\citep{wang2025chattime}. TimeCMA uses a frozen
LLM to embed prompts that a separate time-series model combines with the series
to forecast~\citep{liu2025timecma}. However,
\citet{tan2024useful} find that removing the language model from several such
forecasters does not hurt accuracy. LLMs also
forecast binary events from retrieved news~\citep{halawi2024forecasting} and are
evaluated on ForecastBench~\citep{karger2025forecastbench}.

Closer to this setting,
Time-MMD~\citep{liu2024timemmd} pairs numeric series with text, Context is
Key~\citep{williams2025context} constructs tasks whose forecasts require textual
context, and \citet{liu2026rethinking} revisit how multimodal forecasts are
evaluated. These benchmarks evaluate the forecast itself, while \bench evaluates the decision that an optimizer makes from it.

\paragraph{LLMs and optimization.}
A separate line of work applies LLMs to the optimization step itself. OptiMUS and
LLMOPT formulate optimization problems and generate solver code or numerical
solutions~\citep{ahmaditeshnizi2024optimus,jiang2024llmopt}, and OptiBench
evaluates how well LLMs formulate and solve such problems~\citep{yang2024optibench}.
LLM agents also design decomposition algorithms for large-scale
problems~\citep{cheng2026decompgym}, translate user requests into checked updates to deployed optimization models before re-solving~\citep{ye2026reopt},
and select among Pareto-optimal solutions from natural-language
preferences~\citep{jovine2026listen}. In \bench, the optimization formulation is
fixed and text informs only the forecast of the uncertain quantity.

\section{Problem setting}
\label{sec:design}

\begin{figure}[!ht]
\centering
\includegraphics[width=\linewidth]{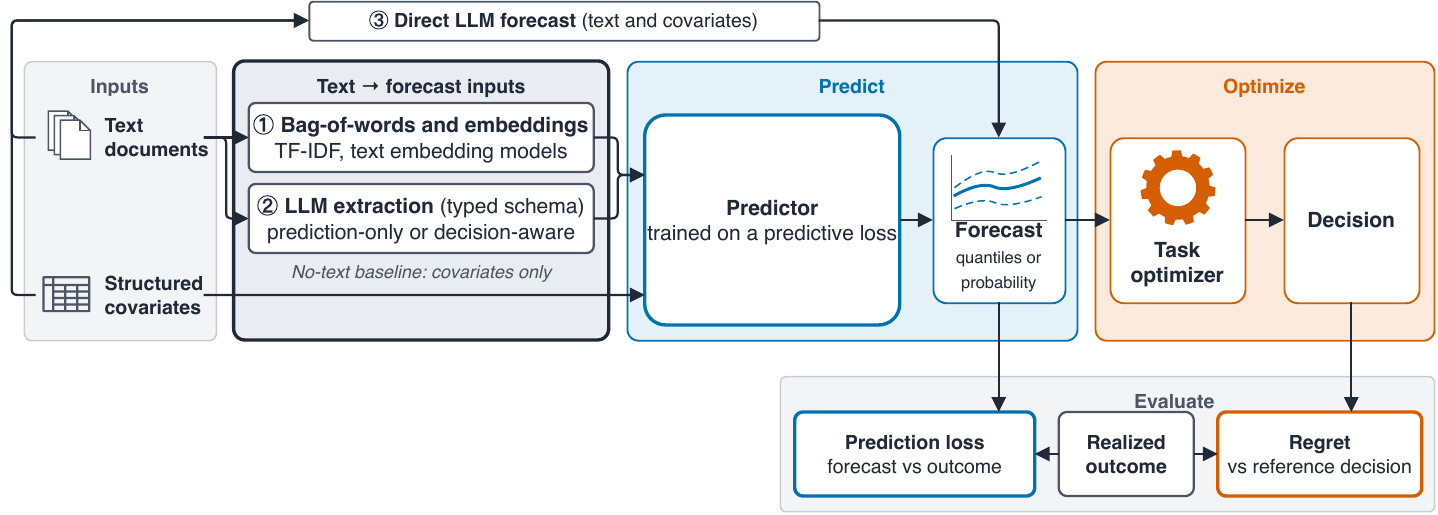}
\caption{Predict-then-optimize with textual information. Text enters through bag-of-words or embedding features (1) or LLM-extracted fields (2) that feed a trained predictor, or through a direct LLM forecast (3) that replaces the predictor. Every forecast feeds the same optimizer, and each method is compared with the no-text baseline in prediction loss and regret.}
\label{fig:pipeline}
\end{figure}

\subsection{Predict-then-optimize with textual information}
\label{sec:pto_text}

For each decision instance $i$, the decision maker observes numerical
covariates $x_i$ (structured attributes and recent history) and textual context
$C_i$, the documents available at decision time. The decision maker then chooses
a decision $z$ from the feasible set $\mathcal{Z}_i$ before the outcome is
revealed. The outcome is a random variable $Y_i$ with realization $y_i$, and the decision incurs cost $c_i(z,y_i)$. The optimal decision $z_i^\star$ given the covariates and text solves
the contextual stochastic optimization problem
\begin{equation*}
    z_i^\star
    \in\argmin_{z\in\mathcal{Z}_i}\mathbb{E}\left[c_i(z,Y_i)\mid x_i,C_i\right].
\end{equation*}
Because the conditional law of $Y_i$ given $x_i,C_i$ is unknown, predict-then-optimize replaces it with
a forecast $\widehat{q}_i$ that gives, for each item $j$ of the instance (an SKU,
product, stock, fuel series, or vulnerability), either a few quantiles or an
event probability. Each
task's optimizer is a rule $\pi_i$ that maps forecast statistics to a decision,
giving $\widehat{z}_i=\pi_i(\widehat{q}_i)$.

Only Inventory Planning builds a demand distribution from its forecast quantiles, whereas the other four rules read a median or an event probability
directly. On Patch
Prioritization and Fuel Purchase Timing, whose costs are linear in a binary
outcome, the rule applied to the true probabilities returns $z_i^\star$, except
on Fuel Purchase Timing when carrying a purchase costs more than the loss it
avoids. On the three quantile tasks, the rule approximates $z_i^\star$ from a
few quantiles, so even exact quantiles need not yield $z_i^\star$. Any rule that produces
$\widehat{q}_i$ defines a method. Within a task, the optimizer, constraints, and
cost parameters are fixed across methods, so methods differ only in their
forecasts and text enters solely through the forecast.

A text representation $g$ maps the textual context, and optionally the
covariates, to a feature vector $e_{ij}=g(x_{ij},C_{ij})$ for item $j$ of instance $i$, with $e_{ij}=()$ for the
no-text baseline. Here $x_{ij}$ and $C_{ij}$ are the item's covariates and documents, and $e_{ij}=e_i$ when the instance shares one feature vector. A predictor $f$ learned from training data then maps the
covariates and features to the forecast,
\begin{equation*}
    \widehat{q}_{ij}=f(x_{ij},e_{ij}).
\end{equation*}
TF--IDF and pretrained sentence embeddings are representations of this kind.
They are inexpensive and require no knowledge of the task. Because they encode the entire document, a predictor with limited training data must
learn which combinations of text features predict the outcome.

\subsection{Roles of LLMs}
\label{sec:llm_roles}

An LLM enters this pipeline in two ways (Figure~\ref{fig:pipeline}): as the text
representation $g$, or in place of both $g$ and the predictor $f$.

\paragraph{Extraction.} Let $S$ be a small task-specific schema of bounded
numeric or categorical fields, such as the direction and magnitude of an effect
stated in a document. The LLM $g_S$ uses the documents $C_{ij}$ and selected numerical
inputs $u_{ij}$ to populate schema $S$. The resulting fields $e_{ij}$ feed the
trained predictor.
\begin{equation*}
    e_{ij}=g_S(u_{ij},C_{ij}),\qquad \widehat{q}_{ij}=f(x_{ij},e_{ij}).
\end{equation*}
The predictor combines these fields with the structured covariates, just as with
any other representation. Unlike TF--IDF and embeddings, extraction uses the
schema to specify what the model should look for, compressing a long document
into a small set of interpretable values from which a predictor can learn with limited training data. Because the LLM only describes the text, the predictor
learns from training data how those fields relate to the outcome.

The change from the no-text baseline includes the effect of dropping training
examples with invalid replies.

\paragraph{Direct forecast.} The LLM $d$ uses the documents $C_{ij}$ and the direct prompt's
numerical inputs $v_{ij}$ to forecast the target.
\begin{equation*}
    \widehat{q}_{ij}=d(v_{ij},C_{ij}).
\end{equation*}
This approach applies the model's knowledge and reasoning in a single step and
trains no predictor on the task. In exchange, the model must map the text onto the
outcome scale without labeled training examples, so a forecast that is plausible in
words can be far off in units.

In both roles, the forecast feeds the same optimizer $\pi_i$, allowing the two
roles to be compared on identical decision instances. The decision maker's goal is also the
same in both: what the LLM takes from the text, whether passed to a predictor
as structured fields or stated directly in the forecast, should lower the
expected decision cost of the resulting pipeline. Describing the optimization structure to the LLM is one way to pursue this
goal, and training the model directly on decision cost is another. The evaluated Dec
prompts take the first approach, and no evaluated prompt receives feedback on decision cost.

\section{Tasks}
\label{sec:tasks}

\bench instantiates this setting across five decision tasks
(Table~\ref{tab:tasks}) covering four decision types: order sizing (Inventory
Planning), item selection (Retail Assortment and Patch Prioritization), capital
allocation (Stock Portfolio), and purchase timing (Fuel Purchase Timing).
In each task, the text matches the documents a decision maker reads before
acting: market briefs, product reviews, vulnerability descriptions, social posts, and
news. Appendix~\ref{app:tasks} provides full specifications, data
sources, timing rules, and limitations for each task.

\begin{table}[!ht]
\caption{Summary of the five tasks. Decision statistic is the part of the forecast that the fixed optimizer uses. SKU: stock-keeping unit. NVD: National Vulnerability Database. CVE: Common Vulnerabilities and Exposures. KEV: Known Exploited Vulnerabilities.}
\label{tab:tasks}
\centering
\footnotesize
\setlength{\tabcolsep}{3pt}
\begin{tabularx}{\linewidth}{@{}>{\raggedright\arraybackslash}p{1.35cm}Y Y Y Y>{\raggedright\arraybackslash}p{1.45cm}@{}}
\toprule
Task & Data and text & Forecast & Decision statistic & Decision and constraint & Test periods \\
\midrule
Inventory & Synthetic (8 SKUs), generated market documents & Demand quantiles & 10\% and 50\% quantiles of a three-point demand distribution & Order quantities, shared capacity cap & 32 random seeds \\
Assortment & Amazon, prior-quarter verified reviews & Next-quarter review-count quantiles (hundreds) & Median attractions, weighed against margins & Product selection per family, size cap & 10 quarters \\
Patching & NVD, published CVE descriptions & KEV listing probability in the 180 days after publication month-end & Expected loss avoided by each patch, weighed against its cost under the budget & Vulnerabilities to patch, monthly cost budget & 9 monthly cohorts \\
Portfolio & StockNet (14 stocks), tweets through the decision close & Next-day excess return quantiles & Median return as the point forecast & Long-only weights, fully invested, position caps & 10 trading dates \\
Fuel & Time-MMD (9 U.S. gasoline series), dated reports and news & Probability that next week's price rise exceeds the carrying cost & Probability compared with a cost-ratio threshold & Pre-buy or wait per series & 10 test blocks \\
\bottomrule
\end{tabularx}
\end{table}

Each task's fixed optimizer $\pi$ targets one of the contextual stochastic
optimization problems below, written for a single decision instance with the
index $i$ dropped. Given covariates $x$ and text $C$, the decision maker
chooses $z\in\mathcal{Z}$ before the outcome $Y$ is revealed to minimize
expected cost conditioned on $x$ and $C$ (profit tasks are written as
maximization). The index $j$ runs over the $n$ items in the instance, so
$z=(z_j)$ and $Y=(Y_j)$. The optimizer $\pi$ substitutes the forecast for the
conditional distribution or expectation of $Y_j$: the quantiles
$\widehat{q}_{j,\alpha}$ at levels $\alpha\in\mathcal{A}=\{0.1,0.5,0.9\}$ on
quantile tasks, and the probability $\widehat{p}_j$ that $Y_j=1$ on binary
tasks. Task-specific symbols are defined below.

\textbf{Inventory Planning} (Inventory) models a retailer ordering stock for
multiple products under a shared capacity limit before demand is realized. A
synthetic generator draws a hidden market state, demand for each stock-keeping
unit (SKU) from that state, and market documents $C$ describing it. For SKU
$j$, the uncertain outcome is demand $Y_j$ and the decision is order quantity
$z_j\geq 0$. Each unit sold earns price $p_j$, each leftover unit returns
salvage value $b_j$, each ordered unit costs $c^{\mathrm{ord}}_j$, and total orders cannot
exceed shared capacity $\kappa$. With $(u)_+=\max(u,0)$, the order quantities solve
\begin{equation*}
\max_{z\geq 0}\ \sum_{j=1}^{n}\mathbb{E}\!\left[p_j\min(z_j,Y_j)+b_j(z_j-Y_j)_+-c^{\mathrm{ord}}_jz_j\;\middle|\;x,C\right]
\quad\text{s.t.}\quad \sum_j z_j\leq \kappa .
\end{equation*}

Let $\delta_v$ denote a point mass at $v$ and $w_\alpha$ the probability weight that the optimizer assigns to quantile level $\alpha$. The
optimizer replaces the conditional distribution of $Y_j$ with
$\sum_{\alpha\in\mathcal{A}}w_\alpha\,\delta_{\widehat{q}_{j,\alpha}}$. When the capacity binds, the optimizer assigns units across SKUs in order of their expected marginal profit under this distribution. A unit's profit drops at $\widehat{q}_{j,0.1}$ and again at $\widehat{q}_{j,0.5}$, so these two quantiles and the margins set the orders.

\textbf{Fuel Purchase Timing} (Fuel) models a buyer deciding each week whether
to pre-buy next week's fuel or wait, where pre-buying pays off only if the
price rises sufficiently. The task uses weekly U.S. gasoline price series
paired with dated reports and news from Time-MMD~\citep{liu2024timemmd}. Reports and news published at least seven days before the decision week form
the text $C$, with news alone on test weeks. For series $j$, the outcome
$Y_j\in\{0,1\}$ indicates whether the price rises from the current week to the
next by more than the one-week carrying cost $h_j$. The decision
$z_j\in\{0,1\}$ pre-buys next week's volume ($z_j=1$) or waits ($z_j=0$).
Pre-buying costs $h_j$ plus a residual loss $r^{\mathrm{fuel}}_j$ when $Y_j=1$, while
waiting incurs the expected rise loss $L^{\mathrm{fuel}}_j>r^{\mathrm{fuel}}_j$, estimated on the training
window, when $Y_j=1$.

The threshold rule below targets, for each series independently, the solution of
\begin{equation*}
\min_{z_j\in\{0,1\}}\ \mathbb{E}\!\left[z_j\,(h_j+Y_jr^{\mathrm{fuel}}_j)+(1-z_j)\,Y_jL^{\mathrm{fuel}}_j\;\middle|\;x,C\right].
\end{equation*}
The optimizer replaces $\mathbb{E}[Y_j\mid x,C]$ with $\widehat{p}_j$ clipped to
$[0,1]$ and sets $\widehat{z}_j=1$ exactly when this probability is at least the threshold
$h_j/(L^{\mathrm{fuel}}_j-r^{\mathrm{fuel}}_j)$.

\textbf{Retail Assortment} (Assortment) models a retailer selecting which
products in a family to offer when customers choose among offered items. The
task uses Amazon product reviews~\citep{hou2024bridging}, with the prior
quarter's verified reviews forming the text $C$. For a family of $n$ products,
the uncertain outcome $Y_j$ is product $j$'s next-quarter count of verified
reviews divided by 100, serving as its attraction weight in a multinomial logit
(MNL) choice model where customers choose in proportion to attraction. The
decision $z_j\in\{0,1\}$ indicates whether product $j$ is offered, subject to
offering at most $K$ products. With product margin $m_j$ and the no-purchase
option normalized to attraction weight 1, the assortment maximizes expected
margin per customer:
\begin{equation*}
\max_{z\in\{0,1\}^n}\ \mathbb{E}\!\left[\frac{\sum_{j}m_jY_jz_j}{1+\sum_{j}Y_jz_j}\;\middle|\;x,C\right]
\quad\text{s.t.}\quad \sum_j z_j\leq K .
\end{equation*}
The optimizer replaces $Y_j$ with $\widehat{q}_{j,0.5}$ and evaluates the ratio at
these medians, which approximates the expected ratio.

\textbf{Patch Prioritization} (Patching) models a security team that can patch
only a small share of each month's newly disclosed vulnerabilities and must
prioritize those likely to be exploited. The task uses new Common
Vulnerabilities and Exposures (CVE) records from the National Vulnerability
Database (NVD), with each published NVD description forming the text $C$. Among
the month's $n$ CVEs, $Y_j\in\{0,1\}$ indicates whether CVE $j$ enters the
Known Exploited Vulnerabilities (KEV) catalogue of the U.S. Cybersecurity and
Infrastructure Security Agency (CISA) within 180 days after its publication
month, and $z_j\in\{0,1\}$ indicates whether it is patched. A listed CVE incurs
proxy loss $L^{\mathrm{patch}}_j$ if unpatched and residual loss $r^{\mathrm{patch}}_j<L^{\mathrm{patch}}_j$ if patched. Patch
costs $k_j$ enter only through the monthly budget $B$. The patch set solves
\begin{equation*}
\min_{z\in\{0,1\}^n}\ \mathbb{E}\!\left[\sum_j Y_j\big((1-z_j)L^{\mathrm{patch}}_j+z_jr^{\mathrm{patch}}_j\big)\;\middle|\;x,C\right]
\quad\text{s.t.}\quad \sum_j k_jz_j\leq B .
\end{equation*}
The optimizer replaces $\mathbb{E}[Y_j\mid x,C]$ with $\widehat{p}_j$, yielding
$\max_z\sum_j z_j\widehat{p}_j(L^{\mathrm{patch}}_j-r^{\mathrm{patch}}_j)$ under the same budget.

\textbf{Stock Portfolio} (Portfolio) models an investor setting next-day
portfolio weights after reading the day's social media posts about those
stocks. The task uses StockNet tweets and prices~\citep{xu2018stock}, with
tweets from the 24 hours up to the decision-day close
forming the text $C$.
The uncertain outcome $Y$ is the vector of next-day excess returns for $n$
stocks, and $z$ is the vector of portfolio weights. The objective maximizes
expected return minus a risk penalty with weight $\gamma$ on the covariance
$\Sigma$ of prior daily returns and a turnover cost $\tau$ per unit of change
from the equal-weight portfolio $z^{\mathrm{prev}}$. Weights are long only,
fully invested, and capped at $\bar{z}$ per stock:
\begin{equation*}
\max_{z}\ \mathbb{E}\!\left[Y^{\top}z\mid x,C\right]-\gamma\,z^{\top}\Sigma z-\tau\,\lVert z-z^{\mathrm{prev}}\rVert_1
\quad\text{s.t.}\quad \sum_j z_j=1,\ \ 0\leq z_j\leq \bar{z} .
\end{equation*}

Because $\Sigma$ and $z^{\mathrm{prev}}$ are known at decision time, the
objective is linear in $Y$ and depends on the forecast only through the
conditional mean of each return. The optimizer uses the forecast median
$\widehat{q}_{j,0.5}$ in its place, which equals the mean when the return
distribution is symmetric about its median. Because the weights sum to one,
adding the same constant to every predicted return leaves the allocation
unchanged but can change the pinball loss of the median forecast.

\paragraph{Inputs available at decision time.}
Because the real-data tasks are backtests, each test period trains on labels
known at its decision time, uses documents available by then, and evaluates
outcomes realized after it. Patch Prioritization and Stock Portfolio are checked
against archived records. Retail Assortment and Fuel Purchase Timing rely on
source timestamps and reporting windows, and two Retail Assortment fields,
helpful-vote counts and prices, come from a 2023 snapshot.
Appendix~\ref{app:availability} gives the checks and the limits of each source.

\section{Evaluation protocol}
\label{sec:protocol}

Every text-feature method is trained, tuned, and evaluated under a shared protocol
across the five tasks, and every direct forecast passes through the same
optimizer and evaluator.

\paragraph{Data splits.}
On the real-data tasks, data are ordered chronologically and rolled across a
sequence of \emph{test periods}. For each period, every text-feature method and
the no-text baseline select hyperparameters by forward validation and then train
the final predictor, using only data whose outcomes are known at the period's
decision time. Retail Assortment tests on ten quarters, Fuel Purchase Timing on
ten 63-week blocks, Patch Prioritization on nine monthly cohorts, and Stock
Portfolio on ten trading dates (Appendix~\ref{app:tasks} gives the windows).
Synthetic Inventory Planning instead uses random seeds 7 to 38, each generating
an independent dataset of 512 training, 128 validation, and 128 test events.

\subsection{Methods}

Every text method is compared with the \emph{no-text} baseline, which trains
the predictor on structured numerical and categorical covariates alone. Three
text representations add sparse or dense text features to the same predictor:
\emph{TF--IDF}~\citep{sparckjones1972tfidf,salton1988termweighting}, built from
the training units of each test period, and two frozen sentence encoders,
\emph{Granite-Emb}~\citep{awasthy2025granite} and
\emph{EmbeddingGemma}~\citep{vera2025embeddinggemma}.

Text features, including the LLM-extracted fields, are computed per
\emph{extraction unit}. On Inventory Planning and Fuel Purchase Timing, the
unit is the decision instance, and all its SKUs or series share its features.
On the other three tasks, the unit is one item: a CVE with its description, a
product with its prior-quarter reviews (at most 12, up to 6,000 characters), or
a ticker with its tweets (at most 20, up to 3,000 characters). The predictor
forecasts each item from its own covariates and these features, and the
optimizer decides over the items of the instance, jointly on every task except
Fuel Purchase Timing, where each series is decided separately.

The LLM methods use four models: Gemma~4~E2B, E4B, and
31B~\citep{gemmateam2026gemma4}, with publicly released weights (2.3 billion and
4.5 billion effective parameters and 31 billion parameters, respectively), and
GPT-6-Luna~\citep{openai2026gpt6luna}, accessed through a commercial API. Each
model runs the three LLM methods below, and method labels append the method
name to the model name (for example, Gemma-E2B-Pred or
GPT-6-Luna-Direct).

\emph{LLM feature extraction} prompts the model to read the documents and fill
a compact, task-specific schema of bounded numeric or categorical fields, which
the predictor combines with the structured covariates. Extraction runs under two
prompts on the same inputs. \emph{Pred} supplies selected numerical inputs and
asks for the schema fields. \emph{Dec} also states the optimization problem: the decision variables and
their domain, the objective, and the constraints
(Appendix Table~\ref{tab:prompt_tasks}).
Both prompts rate only signals stated in the text and assign neutral values
otherwise.

The five schemas were finalized before any reported extraction ran. GPT-6-Astra
and Claude Fable 5.2 each proposed a schema for each task from the task
description, the decision, the structured covariates, and the documents of 30
training units of the first test period, without access to outcomes or results.
A merged draft was revised over two rounds until both models agreed. These
schemas replaced those of earlier development runs, whose test results were
known when the replacement was decided, and results with the new schemas were
first examined after the freeze.

\emph{Direct} prompts the model, without task-specific training or labeled
examples, to output the forecast itself as a structured JSON reply, with no
trained predictor. An invalid reply takes the linear no-text forecast.
Appendix~\ref{app:protocol} gives the prompt structure and output rules, and the
released code contains the full prompts.

\paragraph{Evaluating new methods.}
Because text-feature methods share the predictor class, optimizer, and
evaluator, adding one requires a feature vector for each extraction unit and a
registration entry described in the release guide. The released code then
trains the predictors under the same tuning rule, applies each task's
optimizer, and reports prediction loss and regret. A new direct method supplies forecasts
in the task's format and passes through the same optimizer and
evaluator.

\subsection{Metrics}
\label{sec:metrics}

The evaluator reports two metrics per method, measuring forecast accuracy and
decision quality. Let $\widehat{q}_{ia}$ denote the forecast of method $a$ on
instance $i$, and let $\widehat{z}_{ia}=\pi_i(\widehat{q}_{ia})$ denote the
resulting decision.

\paragraph{Prediction loss.}
Instance $i$ contains $n_i$ items with outcome vector $y_i=(y_{ij})$. On
Inventory Planning, Retail Assortment, and Stock Portfolio, every method
forecasts quantiles at the levels $\alpha\in\mathcal{A}=\{0.1,0.5,0.9\}$, and
$\widehat{q}_{iaj,\alpha}$ is the forecast of item $j$ at level $\alpha$. The
test loss averages over a set $\mathcal{S}\subseteq\mathcal{A}$ of evaluated levels:
$\mathcal{S}=\mathcal{A}$ on Inventory Planning, whose optimizer uses the two
lower levels, and $\mathcal{S}=\{0.5\}$ on Retail Assortment and Stock
Portfolio, whose optimizers use only the median.
Prediction loss is the pinball loss $\pinball$ averaged
over items and evaluated levels, with $\mathbf{1}\{\cdot\}$ the indicator function:
\begin{equation*}
 \pinball(\widehat{q}_{ia},y_i)
 = \frac{1}{n_i|\mathcal{S}|}\sum_{j=1}^{n_i}\sum_{\alpha\in\mathcal{S}}
   \left(\alpha-\mathbf{1}\{y_{ij}<\widehat{q}_{iaj,\alpha}\}\right)
   \left(y_{ij}-\widehat{q}_{iaj,\alpha}\right).
\end{equation*}
On Inventory Planning and Retail Assortment, the predictors are trained on the
log of the outcome, and their quantiles are mapped back to the original scale
before evaluation.

On Fuel Purchase Timing and Patch Prioritization, each $y_{ij}$ is binary,
$\widehat{p}_{iaj}$ is the predicted probability that $y_{ij}=1$, and prediction
loss is the Brier loss averaged over items,
$\frac{1}{n_i}\sum_{j=1}^{n_i}(\widehat{p}_{iaj}-y_{ij})^2$. The optimizer uses
this probability directly.

\paragraph{Regret.}
Regret compares the realized cost $c_i(\widehat{z}_{ia},y_i)$ with that of a
reference decision $z_i^{\mathrm{ref}}\in\argmin_{z\in\mathcal{Z}_i}c_i(z,y_i)$, the hindsight optimum
computed with the realized outcome. On
Inventory Planning, the reference is instead the optimum over 200 scenarios
drawn from the event's generating demand law. Regret $R_{ia}$ is the resulting cost gap:
\begin{equation*}
    R_{ia}=c_i(\widehat{z}_{ia},y_i)-c_i(z_i^{\mathrm{ref}},y_i).
\end{equation*}
Two methods compared on the same instance share $z_i^{\mathrm{ref}}$, so their
difference in regret equals their difference in realized cost. Regret is reported
in task units: profit per event on Inventory Planning, expected margin per
customer on Retail Assortment, proxy loss per monthly cohort on Patch
Prioritization, the realized objective per date on Stock Portfolio, and cost per
week summed over the nine series on Fuel Purchase Timing.
Table~\ref{tab:main_results} multiplies Patch Prioritization prediction loss and
both Stock Portfolio columns by $10^{3}$.

\subsection{Hyperparameter tuning and inference}
\label{sec:selection}

Every text-feature method and the no-text baseline use two predictor classes: a
linear predictor (a linear quantile model on the quantile tasks and $\ell_2$-penalized
logistic regression on the binary tasks) and gradient-boosted trees. On the
quantile tasks, both train and tune on the pinball loss over all three levels,
and on the binary tasks they train on log loss and tune on Brier loss.

Each text-feature method is compared with the no-text baseline of the same
predictor, and each direct forecast with the linear one, through the mean
difference in prediction loss and in regret over seeds or test periods, so
negative values favor the text method. Each regret difference in
Figure~\ref{fig:forest} carries an unadjusted 95\% bootstrap confidence
interval, obtained by resampling blocks of adjacent test periods on the
real-data tasks and seeds on Inventory Planning. The figure divides the
difference and its interval by the mean no-text regret to show percentages.

For each task and predictor, three text representations and eight LLM
extractions are tested against no text. The
$p$-values are corrected for the number of methods tested, and a difference is
called significant when its corrected $p$-value is below 0.05. Differences
between the Dec and Pred prompts and the direct forecasts are reported without
significance tests. Appendix~\ref{app:inference_mechanics} gives the test, the
correction, and the resampling settings.

\section{Results}
\label{sec:evidence}

Table~\ref{tab:main_results} gives prediction loss and regret for every method
on the five tasks. Appendix Table~\ref{tab:validity} reports the share of test
forecasts that use each LLM's own output, and Appendix~\ref{app:main_notes}
adds notes on individual entries.

\begin{table}[!ht]
\centering
\caption{Test-split prediction loss and regret in task units (lower is better). Panels (a) and (b) use linear and gradient-boosted predictors. Panel (c) uses direct LLM forecasts with No-text fallbacks. \textbf{Bold} marks the best value in each column within a panel.}
\label{tab:main_results}
\footnotesize
\setlength{\tabcolsep}{3.2pt}
\begin{tabular}{lrrrrrrrrrr}
\toprule
& \multicolumn{2}{c}{Inventory} & \multicolumn{2}{c}{Assortment} & \multicolumn{2}{c}{Patching} & \multicolumn{2}{c}{Portfolio ($\times10^{3}$)} & \multicolumn{2}{c}{Fuel} \\
\cmidrule(lr){2-3} \cmidrule(lr){4-5} \cmidrule(lr){6-7} \cmidrule(lr){8-9} \cmidrule(lr){10-11}
 & Pred. loss & Regret & Pred. loss & Regret & Pred. loss & Regret & Pred. loss & Regret & Pred. loss & Regret \\
 & & & & & ($\times10^{3}$) & & & & & \\
\midrule
\multicolumn{11}{@{}l}{\textbf{Panel (a): linear predictor} \emph{(linear quantile model; logistic regression on Patching and Fuel)}} \\
\midrule
No-text & \textbf{2.671} & \textbf{52.8} & 0.0819 & 1.045 & 1.4581 & 713.1 & 9.82 & 8.41 & 0.197 & 66.1 \\
TF--IDF & 3.227 & 72.5 & 0.0779 & 1.112 & 1.4579 & \textbf{597.8} & 33.00 & 9.92 & 0.249 & 78.7 \\
Granite-Emb & 3.457 & 68.7 & \textbf{0.0774} & 1.277 & 1.4584 & 655.0 & 29.58 & 8.42 & 0.210 & 74.4 \\
EmbeddingGemma & 3.944 & 84.3 & 0.0788 & 1.682 & 1.4577 & 617.3 & 52.54 & \textbf{7.24} & 0.208 & 76.6 \\
Gemma-E2B-Pred & 2.672 & 54.5 & 0.0796 & 1.061 & 1.4580 & 615.4 & 9.30 & 8.24 & 0.197 & 66.8 \\
Gemma-E2B-Dec & 2.673 & 54.5 & 0.0789 & 1.085 & 1.4580 & 615.4 & 9.34 & 8.54 & 0.196 & 66.8 \\
Gemma-E4B-Pred & 2.679 & 55.5 & 0.0781 & 0.978 & \textbf{1.4574} & 664.0 & 9.42 & 8.34 & 0.192 & 65.4 \\
Gemma-E4B-Dec & 2.678 & 55.3 & 0.0784 & 0.952 & 1.4588 & 713.6 & 9.46 & 8.73 & 0.196 & 65.7 \\
Gemma-31B-Pred & 2.689 & 55.8 & 0.0790 & 0.913 & 1.4604 & 683.8 & 9.90 & 8.46 & 0.198 & 66.2 \\
Gemma-31B-Dec & 2.689 & 56.2 & 0.0792 & \textbf{0.904} & 1.4606 & 683.8 & \textbf{8.92} & 7.47 & 0.194 & 66.3 \\
GPT-6-Luna-Pred & 2.674 & 55.8 & 0.0792 & 0.967 & 1.4588 & 703.3 & 9.77 & 7.95 & \textbf{0.185} & \textbf{64.5} \\
GPT-6-Luna-Dec & 2.674 & 55.8 & 0.0798 & 0.959 & 1.4641 & 674.5 & 10.56 & 9.98 & 0.190 & 64.7 \\
\midrule
\addlinespace[4pt]
\multicolumn{11}{@{}l}{\textbf{Panel (b): boosted-tree predictor} \emph{(histogram gradient boosting)}} \\
\midrule
No-text & 2.695 & 51.9 & 0.0469 & 0.455 & 1.4558 & 772.2 & 5.20 & 6.97 & 0.192 & 64.5 \\
TF--IDF & 2.708 & 54.1 & 0.0480 & \textbf{0.401} & 1.4755 & 754.1 & 5.13 & 7.60 & 0.196 & 64.7 \\
Granite-Emb & 2.722 & 55.1 & 0.0479 & 0.432 & 1.4715 & 707.1 & \textbf{4.82} & \textbf{6.42} & 0.181 & \textbf{59.6} \\
EmbeddingGemma & 2.726 & 55.1 & 0.0481 & 0.519 & 1.4614 & 721.4 & 5.18 & 8.68 & \textbf{0.175} & 61.1 \\
Gemma-E2B-Pred & 2.619 & 47.4 & 0.0466 & 0.492 & 1.4545 & 703.3 & 5.13 & 6.84 & 0.196 & 65.0 \\
Gemma-E2B-Dec & 2.621 & 47.7 & 0.0466 & 0.457 & 1.4563 & \textbf{683.8} & 5.30 & 8.36 & 0.207 & 67.9 \\
Gemma-E4B-Pred & 2.573 & 45.9 & \textbf{0.0464} & 0.452 & 1.4674 & 703.0 & 5.18 & 7.67 & 0.184 & 63.4 \\
Gemma-E4B-Dec & 2.583 & 46.2 & 0.0465 & 0.469 & 1.4581 & 722.8 & 5.15 & 7.27 & 0.200 & 66.3 \\
Gemma-31B-Pred & 2.518 & 40.1 & 0.0467 & 0.446 & 1.4535 & 703.3 & 5.00 & 8.12 & 0.191 & 64.7 \\
Gemma-31B-Dec & 2.511 & \textbf{39.6} & 0.0465 & 0.425 & \textbf{1.4521} & 703.3 & 5.29 & 7.77 & 0.190 & 63.9 \\
GPT-6-Luna-Pred & 2.510 & 40.1 & 0.0470 & 0.450 & 1.4539 & \textbf{683.8} & 5.30 & 7.63 & 0.186 & 63.6 \\
GPT-6-Luna-Dec & \textbf{2.508} & 39.8 & 0.0468 & 0.436 & 1.4546 & \textbf{683.8} & 5.24 & 7.24 & 0.192 & 65.8 \\
\midrule
\addlinespace[4pt]
\multicolumn{11}{@{}l}{\textbf{Panel (c): direct forecast}} \\
\midrule
Gemma-E2B-Direct & 43.975 & \textbf{117.4} & $6.0\times10^{4}$ & 8.93 & 477 & \textbf{712.9} & 7.37 & \textbf{7.14} & 0.221 & 74.1 \\
Gemma-E4B-Direct & 5.121 & 137.7 & 7.24 & 6.29 & \textbf{2.15} & 811.6 & 9.36 & 7.58 & 0.228 & 88.9 \\
Gemma-31B-Direct & 5.301 & 137.8 & \textbf{0.0973} & \textbf{0.650} & 23.4 & 792.0 & 5.29 & 7.21 & 0.191 & 75.1 \\
GPT-6-Luna-Direct & \textbf{5.031} & 131.1 & 6.31 & 7.25 & 56.6 & 813.1 & \textbf{5.13} & 7.61 & \textbf{0.172} & \textbf{61.4} \\
\bottomrule
\end{tabular}
\end{table}

\subsection{Does text lower regret?}
\label{sec:rq_text}

On synthetic Inventory Planning, the predictor determines whether text lowers
or raises regret (Figure~\ref{fig:forest}, with corrected tests in Appendix
Table~\ref{tab:app_paired_d}). Under boosted trees, every LLM extraction
significantly lowers regret with either prompt, most for Gemma-31B and
GPT-6-Luna, whereas TF--IDF and both sentence embeddings significantly raise it.
Under the linear predictor, all eleven text-feature methods significantly raise
regret, LLM extraction included.

\begin{figure}[!ht]
\centering
\includegraphics[width=\linewidth]{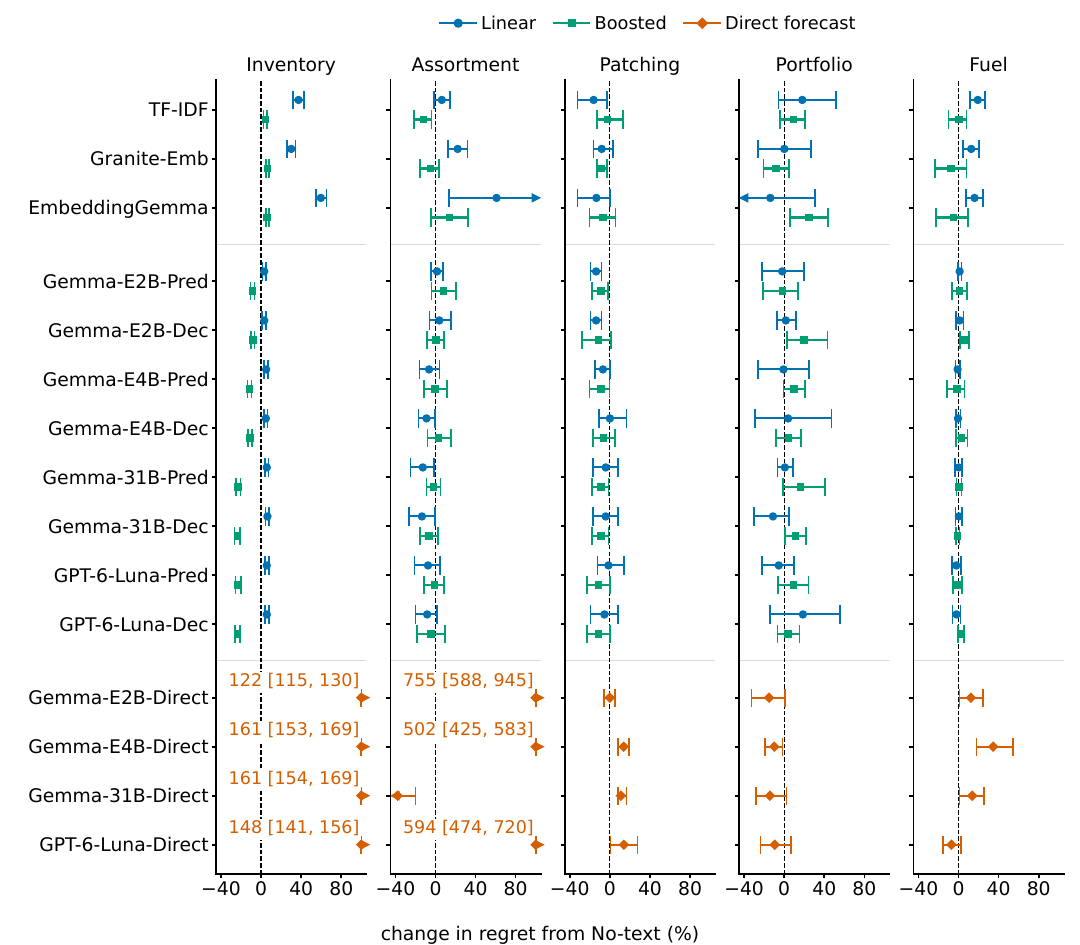}
\caption{Percent change in regret from the no-text baseline of the same predictor (lower is better). Blue circles and green squares are the linear and boosted predictors with 95\% paired intervals, and orange diamonds are direct LLM forecasts compared with the linear no-text baseline. Points beyond 100\% are cut at the arrow, with their mean and interval printed beside it.}
\label{fig:forest}
\end{figure}

On the four real-data tasks, no text method significantly lowers regret under
either predictor. Some point estimates are favorable: under the linear
predictor, nearly every text method lowers mean regret on Patch Prioritization,
and features from Gemma-E4B, Gemma-31B, and GPT-6-Luna lower it on Retail
Assortment by 6\% to 14\%. Under boosted trees, every text-feature method
lowers mean regret on Patch Prioritization.

The predictor class also shifts the no-text baseline. On Retail Assortment, the
linear baseline caps its forecasts at the training maximum, and the boosted
baseline has less than half its regret, below every linear text method. On
Patch Prioritization, the boosted baseline has higher regret than the linear
one. On the real-data tasks, the choice of predictor can therefore matter more
than the choice of text representation.

\subsection{Does a lower prediction loss mean a lower regret?}
\label{sec:structure}

Across the eleven text-feature methods, the changes in prediction loss and
regret are strongly rank-correlated on Inventory Planning and Fuel Purchase
Timing (Figure~\ref{fig:headline}), with a Spearman correlation of 0.95 on both tasks
under boosted trees. There, the loss covers the forecast statistics that set the
decision: both quantiles behind the Inventory Planning orders and the
probability that each Fuel Purchase Timing threshold rule uses. Rank agreement
need not pick the same best method, however: under boosted trees on Fuel
Purchase Timing, EmbeddingGemma has the lowest Brier loss and Granite-Emb the
lowest regret.

On the other three tasks, the ranks agree less. Under the linear predictor, the
correlation is negative on Retail Assortment and weak on Stock Portfolio.
Under boosted trees, it is $-0.19$ on Retail Assortment, 0.49 on Patch
Prioritization, and 0.39 on Stock Portfolio. Evaluating exactly the statistic
the optimizer uses is therefore not enough. On Patch Prioritization, the cost is
linear in a binary outcome. With a linear cost, the optimal decision depends on
the outcome distribution only through its conditional
mean~\citep{elmachtoub2022smart}, which here is the event probability that the
Brier loss evaluates. Even so, the correlation is only moderate.

On Retail Assortment under the linear predictor, every text-feature method
lowers prediction loss, but only six of the eleven lower regret. Granite-Emb has
the lowest prediction loss yet raises regret by 22\%, second only to the 61\%
increase from EmbeddingGemma. The negative correlation arises between the two
groups of methods: in 22 of the 24 pairs of a text representation and an LLM
extraction, the text representation has the lower median loss and the higher
regret. The optimizer values a product set through the median forecasts, the
margins, and a choice-model denominator shared by the selected products, so a
forecast closer to the realized counts on average can still select a worse set.

On Patch Prioritization, the decision separates methods that prediction loss
barely distinguishes. After Platt calibration, the linear text-feature methods
change the No-text Brier loss by $-0.04\%$ to $+0.41\%$, yet they choose
different sets and differ widely in regret. The budget couples the
vulnerabilities, so one costly patch competes with several cheaper ones, and
small changes in the probabilities can change which affordable set has the
highest predicted value. On both tasks, decision quality depends on how the
forecast orders competing feasible solutions, which motivates decision-focused
ranking losses~\citep{mandi2022decision}. Coupling alone does not explain the
disagreement, since Inventory Planning couples all products through a shared
capacity yet agrees strongly.

\subsection{Does describing the optimization structure help?}
\label{sec:dec_pred}

Both prompts fill a schema designed with the decision in view, and the Dec
prompt adds the optimization problem. This addition does not reliably
lower regret. On the four tasks where the Dec prompt states the evaluated objective, it has lower mean regret than
the Pred prompt in 15 of the 32 LLM-predictor pairs and higher regret in the other 17. It raises mean regret in seven of the eight Fuel Purchase Timing
pairs. On Patch
Prioritization, where the Dec prompt also subtracts action costs that the
evaluated optimizer counts only in the budget (Appendix
Table~\ref{tab:prompt_tasks}), four of the eight pairs tie and the other four
split evenly.

\subsection{Can an LLM forecast directly?}
\label{sec:direct}

Direct LLM forecasts bypass the trained predictor and generally raise regret
(Table~\ref{tab:main_results}, panel~(c)). On synthetic Inventory Planning,
all four direct models raise regret above both no-text baselines. On the
real-data tasks, the clearest exception is GPT-6-Luna on Fuel Purchase Timing, whose direct forecast has lower prediction loss and
regret than both no-text baselines. Gemma-31B-Direct on Retail Assortment and
all four direct forecasts on Stock Portfolio fall below the linear no-text
regret but not the boosted one, and Gemma-E4B-Direct mostly falls back to the No-text forecast there after
invalid replies. Three of the four direct models raise regret above both
baselines on Patch Prioritization.

On Retail Assortment, the direct prompt asks for demand on a scale of 100
without naming the target (the verified-review count divided by 100), and every
direct loss exceeds the largest text-feature-method loss, three of them by a
factor of at least 79. On
Patch Prioritization, all four models were prompted for
three quantiles of the binary listing outcome, with the median serving as the
listing probability. These rows therefore evaluate that quantile prompt and do not
measure how well the models state a probability.

\subsection{When does information in the text lower regret?}
\label{sec:positive_control}

A text method can fail because the documents lack the information, the extractor
misses it, the predictor cannot use it, or a better forecast still leads to the
same decision. Synthetic Inventory Planning controls what the documents contain, so
differences in regret there come from the extractor or the predictor. Its
generator writes per-category demand effects in sentence templates, so a
rule-based parser reads every stated effect. This ground-truth extraction also
includes conflict flags and binned effects that the LLM schema lacks, so the gap
between it and an LLM extraction mixes extraction errors with these extra
features.

\begin{figure}[!ht]
\centering
\includegraphics[width=\linewidth]{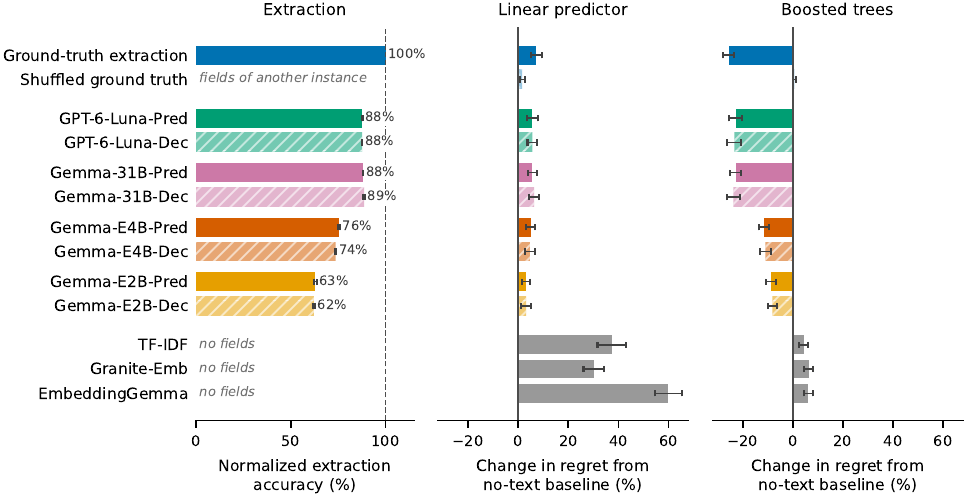}
\caption{Inventory Planning: extraction accuracy (left) and percent change in regret from the no-text baseline of each predictor (middle and right) for every text-feature method, with 95\% intervals over 32 seeds. Hatched bars use the Dec prompt, and text representations extract no fields.}
\label{fig:extraction_accuracy}
\end{figure}

Under the boosted predictor, the ground-truth extraction lowers regret, and
Gemma-31B and GPT-6-Luna come close to it with either prompt
(Figure~\ref{fig:extraction_accuracy}). Gemma-E2B and Gemma-E4B recover less
than half of its reduction, and the text representations raise regret. The
reductions follow extraction accuracy on the four stated category effects,
defined as one minus the mean absolute error of the extracted effects divided by
that of an empty extraction in the same seed. Gemma-31B and GPT-6-Luna extract
these effects most accurately, followed by Gemma-E4B and then Gemma-E2B, and the
Dec prompt leaves accuracy and regret close to their Pred values.

Under the linear predictor, every informative feature set raises regret,
including the ground-truth extraction. Giving each instance the ground-truth fields of another
instance in the same seed and split already raises regret, and matching each
instance with its own fields adds a larger increase, so most of the increase
comes from how the linear predictor uses correctly matched information. One explanation is its additive structure: the features of an
event hold effects for four product categories, and the linear predictor gives
each field one coefficient for all products, so it cannot confine a category
effect to that category's products.

\FloatBarrier
\section{Conclusion}
\label{sec:conclusion}

\bench evaluates text representations, LLM feature extraction, and zero-shot
direct LLM forecasts by the regret of the resulting decisions across five tasks.
Whether text lowers regret depends on the predictor that uses it. On
synthetic Inventory Planning, boosted trees turn the fields from Gemma-31B and
GPT-6-Luna, the two most accurate extractors, into reductions close to those
from the ground-truth extraction, and every LLM extraction lowers regret
significantly. Under a linear predictor, every informative feature set raises
regret, even the ground-truth extraction, consistent with an additive model
that cannot confine category-specific fields to the right products. On the
real-data tasks under the linear predictor, nearly every text method lowers
mean regret on Patch Prioritization, and features from Gemma-E4B, Gemma-31B,
and GPT-6-Luna lower it on Retail Assortment, although none of these
reductions is significant.

The results also show where common practice falls short. Under the linear
predictor, every significant difference is an increase. On Inventory Planning,
Retail Assortment, and Fuel Purchase Timing, whole-document vectors cause the
largest increases, while compact LLM fields raise regret by less or lower it.

Prediction loss is also an unreliable guide to the decision. Under the linear predictor on Retail Assortment, whose optimizer uses only the
median forecast, both embeddings lower prediction loss while raising regret. Finally, adding the optimization problem to an extraction prompt whose
schema was already designed for the decision gives no consistent gain, and
zero-shot direct forecasts generally raise regret above the no-text baseline of either predictor.

\paragraph{Future work.}
Every predictor in this study is trained on a predictive loss, whereas the
direct forecasters are pretrained LLMs applied zero-shot without task-specific
training. Training the text representation and the predictor directly on the
downstream decision cost targets the gap between prediction loss and regret.
\bench supplies the tasks, optimizers, and regret evaluators
required for this training, and the next step is to compare decision-focused
direct forecasters and decision-focused extractors against the no-text baseline
across all five tasks.

\section*{Acknowledgments}
This research was partly supported by the NSF AI Institute for Advances in Optimization (Award 2112533).

\FloatBarrier
\bibliographystyle{abbrvnat}
\bibliography{references}

\appendix
\section{Tasks and data}

\subsection{Task specifications}
\label{app:tasks}

Each task is described in the same order: the data and test periods, the forecast, the decision, and the regret. The code supplement holds the complete configurations.

\paragraph{Inventory Planning.}
\textit{Data.} A synthetic generator draws a latent market state, structured covariates for stock-keeping units (SKUs) in four categories (beverages, snacks, household goods, and personal care), one or two short text briefs, and realized demand. The task has 32 seeds (7 to 38), each with 512 training, 128 validation, and 128 test events.

The demand of a SKU in category $\ell\in\{0,\dots,3\}$, indexed in the order above, depends on the demand regime $g^{\mathrm{reg}}\in\{-2,\dots,2\}$, the trend score $\tau^{\mathrm{trend}}\in\{-1,0,1\}$, the category effect $\delta^{\mathrm{cat}}_\ell$, the event effect $e^{\mathrm{evt}}_\ell$, and the promotion indicator $m^{\mathrm{promo}}$. It is lognormal with mean equal to the SKU's base demand times $\max(0.35,\,1+0.07g^{\mathrm{reg}}+0.04\tau^{\mathrm{trend}}+\delta^{\mathrm{cat}}_\ell+e^{\mathrm{evt}}_\ell+0.12m^{\mathrm{promo}})$. Let $\eta$ be drawn uniformly from $[0.72,1.28]$ per event, $v^{\mathrm{vol}}$ equal 2.8, 6.4, or 11.2 under low, medium, or high volatility, and $\omega\in[0.05,0.75]$ be the supply risk. The standard deviation is $\max(0.8,\,\eta v^{\mathrm{vol}}+3.6\omega)$. With independent noise $\epsilon_\ell$ of mean 0 and standard deviation 0.18, the category effect is $\delta^{\mathrm{cat}}_\ell=\min(0.55,\max(-0.55,\,0.10g^{\mathrm{reg}}+0.08\tau^{\mathrm{trend}}+\epsilon_\ell))$. The event type (none, festival, weather, competitor launch, or supply disruption) adds $(e^{\mathrm{evt}}_\ell)_{\ell=0}^{3}=(0.18,0.12,0.03,-0.02)$ for a festival, $(-0.05,-0.08,0.08,0.14)$ for weather, $(-0.12,-0.10,-0.04,0.02)$ for a competitor launch, and $(-0.08,-0.06,-0.02,-0.04)$ for a supply disruption, in the category order above.

A level brief states every category effect, and a risk brief states volatility and supply risk. Each effect appears as one of five template sentences for one of seven bins, coded $-3$ to $3$ with edges at $\pm0.03$, $\pm0.15$, and $\pm0.35$. Each brief is dropped with probability 0.15, and one is restored if both are dropped. When both remain, each has probability 0.15 of adding a regime or volatility claim that differs from the latent state. The generator can also corrupt individual claims. For each event it draws $\lambda$ uniformly from $[0.60,0.98]$. Each category effect is shrunk and perturbed before binning with probability $0.6(1-\lambda)$. The rule-based parser recovers the stated bin, so the ground-truth extraction carries these errors as well.

\textit{Forecast.} The trained predictors receive the SKU identifier, category, base demand, price, unit cost, salvage value, margin, promotion flag, the mean and standard deviation of lagged sales, the season week, the store index, the region bucket, and the event's capacity. The generator sets the lagged-sales mean from base demand, the trend score, and additive noise, and the lagged-sales standard deviation from base demand and category. Capacity is proportional to the summed true median demand of the event's SKUs, so it carries aggregate information about the regime, the category noise, and the event effects beyond what the text states.

The LLM schema records each effect as a score in $[-1,1]$, and three times the score, rounded and clipped, gives its bin code. Extraction accuracy compares the bin values $0$, $\pm0.085$, $\pm0.225$, and $\pm0.425$ of the extracted effects and the effects stated in the text, as read by the rule-based parser, and a missing field takes the value 0. For SKU demand $y_j$, the predictors train on $\log\max(y_j,0.001)$ and forecast quantiles at levels $\mathcal{A}$. Evaluation uses mean pinball loss in demand units.

\textit{Decision.} The three predicted quantiles define a discrete demand distribution with weights 0.25, 0.5, and 0.25, and a greedy solver chooses orders exactly under a capacity equal to 0.58 times the summed true median demand. For category index $\ell$, within-category SKU index $s\in\{0,1\}$, and $U(a,b)$ an independent uniform draw on $[a,b]$, unit price is $9.5+1.8\ell+0.7s+U(-0.2,0.4)$, unit cost is price times $U(0.42,0.63)$, and salvage value is $\max(0.05,\,0.18\times\text{cost})$. At these costs, a unit ordered above the median forecast has negative expected margin, so the 90\% quantile never changes the order.

\textit{Regret.} The reference decision solves the same problem on 200 demand scenarios per SKU drawn from the generating law. This law uses latent parameters that the inputs reveal only in part, and it does not see realized demand, so regret can be negative. Regret is the reference's realized profit minus the method's realized profit, averaged over test events within each seed.

\paragraph{Fuel Purchase Timing.}
\textit{Data.} Each weekly event pairs nine U.S. retail gasoline price series (the national average, the East Coast and its three subregions, and the Midwest, Gulf Coast, Rocky Mountain, and West Coast regions) with Time-MMD documents~\citep{liu2024timemmd}. The test periods are ten consecutive 63-week blocks starting on 2 April 2012. Each block selects hyperparameters on 26 validation weeks and trains the final predictor on 156 training weeks.

A week is high-volatility when the median over series of the standard deviation of the three latest weekly returns exceeds the 55th percentile of the same statistic over the training weeks. Each block first reserves 13 weeks with both search and report text for the style-shift split. Source availability for this partition is determined before the document embargo. Of the remaining weeks with search text, low-volatility weeks form the main test split and high-volatility weeks form the regime-shift split. For a price week beginning on Monday $d_{\mathrm{Mon}}$, a document is eligible when its reporting window ends from $d_{\mathrm{Mon}}-13$ through $d_{\mathrm{Mon}}-7$ and its latest recognized date, if any, is no later than $d_{\mathrm{Mon}}-7$. In the first archived test week, the price-week key is 9 April 2012, the prompt displays 15 April, and the cutoff is 2 April. Training and validation admit both sources. The main and regime-shift test splits use search documents, and the style-shift split admits reports. All reported results use the main test split.

\textit{Forecast.} The structured features of each series are its current price, its prices one to three weeks earlier, its three latest weekly returns, the mean and standard deviation of its last four weekly prices, its spread to the national price, the month, the week of the year, a summer driving-season indicator, the carrying cost and its rate, the purchase volume, and a series indicator. The binary target equals 1 when the price rises by more than the one-week carrying cost, evaluated under Brier loss.

\textit{Decision.} For each series, the decision is to pre-buy 1,000 gallons or wait. Per gallon, the carrying cost $h_j$ is 0.005 of the current price, the loss $L^{\mathrm{fuel}}_j$ is the mean one-week rise over training weeks whose rise exceeded the carrying cost (at least 0.001), and the residual loss is $r^{\mathrm{fuel}}_j=0.05L^{\mathrm{fuel}}_j$. The rule pre-buys when the forecast probability meets or exceeds the threshold $h_j/(L^{\mathrm{fuel}}_j-r^{\mathrm{fuel}}_j)$, which lies between 0.11 and 0.70 for every series and week.

\textit{Regret.} The reference decision picks the cheaper action per series in hindsight. The regret of a week sums over series and is averaged over the test weeks of each block.

\paragraph{Retail Assortment.}
\textit{Data.} The task uses Amazon Reviews 2023 (Appliances)~\citep{hou2024bridging} and covers 268 product-family-quarter events in test quarters 2018Q1 to 2020Q2. Each test quarter $t_{\mathrm{Q}}$ validates on $t_{\mathrm{Q}}-1$ and trains on $t_{\mathrm{Q}}-9$ through $t_{\mathrm{Q}}-2$. A product is a parent item (\texttt{parent\_asin}), and a family is the first three levels of the category path. A product is a candidate when it has a verified review with text in the preceding quarter and its first verified review falls at least four quarters before the target quarter. Families with fewer than nine eligible products are dropped. Families with more than 30 retain the 30 products with the most verified reviews in the preceding quarter, with ties broken by product identifier.

\textit{Forecast.} The structured features are the verified review counts of the four preceding quarters; the cumulative count and mean rating; the preceding quarter's mean rating, five-star and low-star shares, and mean helpful votes; the listing age; the quarter of the year; and the number of reviews supplied as text. Both predictors also use item-quarter indicators learned on training data, which are zero for unseen test item-quarter identifiers. The text is up to 12 verified reviews from the preceding quarter. The target $y_j$ is the next-quarter verified review count divided by 100. Quantiles are trained on $\log\max(y_j,0.001)$, and the median forecast is evaluated under pinball loss.

\textit{Decision.} The median forecasts serve as attraction weights in a multinomial logit (MNL) model with an outside option of weight 1, and the assortment offers at most $\min(n,\max(3,\lceil0.2n\rceil))$ of a family's $n$ products. Unit margin is 0.30 times the listed price, with missing prices imputed to 30.91 and prices winsorized to $[5,500]$. Because every margin is the same multiple of price, the revenue objective in the Dec prompt (Table~\ref{tab:prompt_tasks}) selects the same assortment as this margin objective. Dinkelbach's iteration solves the problem exactly, with ties broken by item identifier.

\textit{Regret.} The reference assortment uses the realized counts as weights with the same solver, and both assortments are evaluated under the MNL model with the realized weights. Counterfactual purchases are unobserved, so the MNL model and the review-count proxy are part of the evaluated quantity. Regret is averaged over the families of each quarter, and prediction loss over all its products.

\paragraph{Patch Prioritization.}
\textit{Data.} Each monthly cohort contains Common Vulnerabilities and Exposures (CVE) records published that month, excluding records rejected at publication and those in the Known Exploited Vulnerabilities (KEV) catalogue by month-end. The nine test cohorts (June 2025 to February 2026) have 3,015 to 5,479 records and 3 to 9 KEV listings each (54 in total). For test month $t_{\mathrm{M}}$, hyperparameters are selected on five forward folds with validation months $t_{\mathrm{M}}-10$ to $t_{\mathrm{M}}-6$, and the final predictor trains on months $t_{\mathrm{M}}-18$ to $t_{\mathrm{M}}-7$, whose 180-day labels are all known by the decision date.

\textit{Forecast.} The text, CVSS base score, attack vector, attack complexity, privileges required, user interaction, and weakness type are reconstructed as of publication. Record age is measured in days at the month-end decision. The decision date is the last day of the month, and the binary target is entry into the KEV catalogue within 180 days, evaluated under Brier loss. Platt calibration uses the five validation months when they contain at least five positives and five negatives and estimation converges to a finite solution with slope in $(0,10]$.

\textit{Decision.} For CVSS base score $s^{\mathrm{CVSS}}_j$ and attack-vector factor $v^{\mathrm{AV}}_j$ (1.25 network, 1.05 adjacent, 0.85 local, 0.60 physical, 1.00 otherwise), the loss of a listed CVE is $L^{\mathrm{patch}}_j=100(0.5+s^{\mathrm{CVSS}}_j/10)v^{\mathrm{AV}}_j$. Patch cost is 15 times 1.0, 1.4, or 1.1 for low, high, or other attack complexity, and the residual loss is $r^{\mathrm{patch}}_j=0.05L^{\mathrm{patch}}_j$. A record without CVSS fields takes $L^{\mathrm{patch}}_j=100$, cost 15, and $r^{\mathrm{patch}}_j=5$. The budget is 1\% of the month's total patch cost, rounded down in steps of 3. Dynamic programming solves the knapsack exactly, and ties go to the set with the least spend.

\textit{Regret.} The reference decision solves the knapsack with the realized labels. Regret is the realized-loss difference per month, with months weighted equally.

\paragraph{Stock Portfolio.}
\textit{Data.} The task uses StockNet tweets and prices~\citep{xu2018stock} for 14 tickers (AAPL, ABBV, AMGN, BAC, CVX, DIS, INTC, JNJ, JPM, MRK, MSFT, ORCL, PFE, and XOM). The test dates are the first ten (January to May 2014) of 48 dates formed by the first and last eligible trading date of each month in 2014 and 2015, a limit set in the planned design to bound the number of LLM calls. Ticker rows require usable price covariates and tweets in the 24-hour window. A test date requires at least ten eligible rows, one common prior price-bar anchor, 60 aligned earlier return observations for the portfolio, and nonempty training and validation windows spanning 20 and 5 sessions. The validation window follows the training window. The ten selected dates contain 116 ticker-date rows. The tweets begin in January 2014, so the first three dates train on 40, 133, and 144 ticker-sessions and the other seven on 198 to 242.

\textit{Forecast.} The text uses tweets from the 24 hours ending at and including the decision-time close. Each ticker keeps up to 20 tweets whose pseudonymized text fits in 3,000 characters, dropping the oldest first. For each test date, the pseudonymizer learns its mapping from training tweets. Recognized tickers, user handles, URLs, and absolute dates receive type-specific pseudonyms when known and a shared marker for their type when unseen. The structured ticker identifier is retained. The structured features of each ticker are its returns over the previous 1, 5, and 20 sessions, its trading-volume z-score, its sector, a ticker indicator, and its tweet count. The linear predictor and the direct prompt also use the 20-session realized volatility and the target weekday. The boosted predictor omits both fields. The target is the next-day excess return over a 0.0001 daily cash rate, forecast at levels $\mathcal{A}$, and the median forecast is evaluated under pinball loss.

\textit{Decision.} The median forecast enters as the expected return of a long-only, fully invested mean-variance problem with risk weight 5, turnover cost 0.001, position cap 0.20, and the equal-weight portfolio as the previous holding. The covariance matrix comes from up to 60 earlier daily returns with a $10^{-8}$ ridge, and CVXPY with CLARABEL solves the problem.

\textit{Regret.} The reference decision uses the realized returns. Regret is computed per test date, and each date is one unit of paired inference.

\subsection{Sources and access}

Inventory Planning is generated by the supplied code. Amazon Reviews 2023 has no identified redistribution license, and StockNet tweets and prices fall under platform terms, so neither is redistributed. Time-MMD Energy is released under ODC-By 1.0, and its search-result text comes from third-party sources. Patch Prioritization uses the CISA KEV catalogue (CC0 1.0) and the NVD and CVE record histories, whose terms were not separately verified. The code supplement builds each task from the original sources.

\subsection{Historical availability audit}
\label{app:availability}

The availability audit compares each task's input records with its decision times.

\paragraph{Patch Prioritization.}
Text, CVSS, and weakness fields are replayed from NVD history to each CVE's publication time. Status, last-modified, and CISA fields are removed, and CVE identifiers are scrubbed from the text. CVEs rejected and deleted before the local NVD copy was taken are absent. The labels come from KEV catalogue version 2026.09.02, released after the 180-day window of the last cohort closed.

\paragraph{Stock Portfolio.}
The decision time is the close of the trading day before the test date (16:00 America/New\_York, 13:00 on early-close days). The 24-hour text window includes the closing timestamp and excludes the opening timestamp. Covariances and training labels use only returns realized by the close. Adjusted closes reflect adjustments applied at download time.

\paragraph{Retail Assortment.}
Reviews carry the source's posting timestamps without edit history, and reviews from the target quarter or later are excluded. Helpful-vote counts come from the 2023 snapshot, so the mean-helpful-votes feature includes later votes and enters every method, including the No-text baseline. Price and category come from a 2023 metadata crawl. Price enters the optimizer and is imputed for 39.1\% of test products in 2018Q1 and 22.8\% in 2020Q2. Category defines product families.

\paragraph{Fuel Purchase Timing.}
The documents have no publication timestamps, so availability rests on the declared reporting window. The fact column was written by an LLM during preprocessing and partly summarizes source material, so the text is a retrospective reconstruction of the information available at decision time.

\section{Protocol and statistics}
\label{app:protocol_section}

\subsection{Protocol specification}
\label{app:protocol}

\paragraph{Inputs.} Within each task, text methods draw on the same task-defined document window, and every forecast passes through the same optimizer. Structured inputs depend on the method and predictor class. The Fuel Purchase Timing direct prompt includes the stored Sunday anchor date and the document count. Target labels, reference-decision fields, actions, later text, and evaluation metadata are removed first. A difference between two methods is reported only when both produce a forecast, fallbacks included, for every test period of every seed. An invalid reply is replaced as described in Appendix~\ref{app:validity_fallback} and stays in the reported means. A training example with an invalid extraction reply is removed from that method's training data (with its whole product family on Retail Assortment), while the paired No-text baseline trains on all training data.

\paragraph{Text representations.} TF--IDF joins the documents of an extraction unit, lowercases them, and forms alphanumeric unigrams and bigrams. With $N$ training units and $N_h$ units containing term $h$, it keeps up to 1,000 terms that occur in the most training units and weights each term's relative frequency by $1+\log\{(1+N)/(1+N_h)\}$. Granite-Emb is ibm-granite/granite-embedding-small-english-r2 (384 dimensions, 8,192-token context), and EmbeddingGemma is google/embeddinggemma-300m (768 dimensions, 2,048-token context). A document longer than the context is split into chunks whose vectors are averaged by token count. The feature vector of an extraction unit (an event on Inventory Planning and Fuel Purchase Timing, and a product, CVE, or ticker otherwise) is the mean of its $\ell_2$-normalized document vectors.

\paragraph{LLMs.} Gemma 4 E2B, E4B, and 31B run from the official instruction-tuned checkpoints in vLLM with bfloat16 weights, an 8,192-token context, temperature 0, at most 1,024 new tokens, JSON-schema-constrained output, and thinking disabled. Gemma requests are not retried, except that the Gemma direct runs on Fuel Purchase Timing request one fresh reply after an invalid one. Gemma-E2B-Direct retried 58 weeks there, and every retry was invalid again. GPT-6-Luna runs through the OpenAI Batch API with low reasoning effort, strict JSON-schema output, and no retries. Its direct forecasts on Fuel Purchase Timing used the Codex command-line client with the same model, prompts, and schema. The client ignored saved configuration and disabled all tools. Transport failures were final.

\paragraph{Predictors.} Numeric and Boolean fields enter as numbers, and categorical fields use indicator columns. The task-eligible feature policy maps unseen persistent identifiers to a dedicated unknown category. An absent feature coordinate takes value zero.

The linear predictors center features at their training means and scale by their training standard deviations, using scale 1 when the standard deviation is at or below the predictor's numerical threshold. The intercept is unpenalized. The $\ell_2$ penalty is selected from $\{5\times10^{-6},\dots,5\times10^{-1}\}$ in factor-of-10 steps by validation prediction loss, with ties going to the smallest penalty. The quantile predictor learns one weight vector per level by full-batch subgradient descent on the penalized pinball loss (learning rate 0.05, 400 epochs). The probability predictor minimizes the penalized logistic loss with L-BFGS-B.

The boosted predictor uses the histogram gradient-boosted trees of scikit-learn 1.3.0, one quantile regressor per level on the quantile tasks and a classifier on the binary tasks. It selects one of six configurations (7, 15, or 31 leaves crossed with $\ell_2$ penalty 0 or 1) by validation pinball or Brier loss, with ties going to fewer leaves and then to penalty 0. The other settings are 100 boosting iterations, learning rate 0.1, at least 20 samples per leaf, 255 bins, and no early stopping. Both classes sort their three predicted quantiles into increasing order.

\subsubsection{Prompt text}
\label{app:prompt_text}

Each call requests one JSON object. The extraction parser clips finite numeric scores to the field bounds and checks Boolean and categorical values. An extraction call has three blocks in order.
\begin{center}
\begin{minipage}{0.96\linewidth}
\scriptsize
\begin{verbatim}
Instruction (evidence-neutral): Use only explicit evidence in
  the supplied anchor-valid inputs. Treat unsupported signals
  as neutral; do not use outside knowledge.
[context block: Pred or Dec]
[task block: task instruction, JSON schema, documents of the row]
\end{verbatim}
\end{minipage}
\end{center}
The Pred context block supplies the numerical inputs and asks for the schema fields with no decision, action, probability, or forecast. The Dec context block adds the task's optimization problem, with its decision variables, objective, and constraints (last column of Table~\ref{tab:prompt_tasks}) and asks the model to use them only to judge which text signals matter. Both prompts receive the same numerical inputs.

\begin{table}[!ht]
\caption{Task block of the extraction prompt and the optimization structure in the Dec prompt. Signed scores lie in $[-1, 1]$. Prompt-local symbols map to the paper's notation: $q_i$, $x_i$, $a_i$, and $w_i$ are the decision $z_j$, and capacity, cardinality, patch cost, budget, and position limit are $\kappa$, $K$, $k_j$, $B$, and $\bar{z}$. For Patch Prioritization, the prompt context subtracts action costs in the objective, while the evaluated optimizer counts them only in the budget constraint.}
\label{tab:prompt_tasks}
\centering
\scriptsize
\setlength{\tabcolsep}{3pt}
\begin{tabularx}{\linewidth}{@{}>{\raggedright\arraybackslash}p{1.9cm}>{\raggedright\arraybackslash}p{4.6cm}>{\raggedright\arraybackslash}Y>{\raggedright\arraybackslash}p{4.3cm}@{}}
\toprule
Task & Task instruction (opening) & Fields returned & Optimization structure \\
\midrule
Inventory Planning & You extract decision-useful demand signals from a market brief. & \texttt{level\_reading\_present}, \texttt{overall\_demand\_level}, \texttt{home\_goods\_deviation}, \texttt{snack\_deviation}, \texttt{drinks\_deviation}, \texttt{care\_deviation}, \texttt{within\_period\_direction}, \texttt{demand\_driver}, \texttt{risk\_reading\_present}, \texttt{demand\_spread}, \texttt{supply\_delay\_risk}, \texttt{conflicting\_readings}, \texttt{confidence} & \texttt{newsvendor\_capacitated}: maximize scenario-weighted expected profit from nonnegative order quantities; $q_i\ge0$, $\sum_i q_i\le$ capacity \\
Retail Assortment & You extract decision-useful demand signals from the customer reviews a retailer sees for one product at the end of a quarter. Use only the provided reviews, not outside knowledge, and never supply a fact, a rating or a date the reviews do not state. & \texttt{product\_type}, \texttt{repeat\_purchase\_evidence}, \texttt{price\_value\_view}, \texttt{failure\_report}, \texttt{early\_breakdown}, \texttt{fit\_or\_installation\_problem}, \texttt{ongoing\_use\_burden}, \texttt{listing\_or\_fulfillment\_problem}, \texttt{unresolved\_remedy\_problem}, \texttt{customer\_abandonment}, \texttt{sustained\_use\_success}, \texttt{safety\_hazard\_reported}, \texttt{discovery\_led\_purchase}, \texttt{alternative\_availability\_problem}, \texttt{confidence} & \texttt{mnl\_assortment}: maximize expected MNL revenue from the offered products; $x_i$ binary, $\sum_i x_i\le$ cardinality \\
Patch Prioritization & You extract decision-useful vulnerability prioritization signals from CVE text. Use only the provided text, not outside knowledge. & \texttt{product\_class}, \texttt{listed\_vendor\_named}, \texttt{security\_gateway\_or\_remote\_access}, \texttt{exploitation\_reported}, \texttt{public\_exploit\_stated}, \texttt{code\_execution\_impact}, \texttt{privilege\_or\_isolation\_escape}, \texttt{authentication\_or\_security\_bypass}, \texttt{credential\_disclosure}, \texttt{arbitrary\_file\_access}, \texttt{denial\_of\_service\_only}, \texttt{unauthenticated\_access}, \texttt{management\_or\_login\_interface}, \texttt{extra\_precondition\_stated}, \texttt{source\_fix\_note\_style}, \texttt{confidence} & \texttt{budget\_knapsack}: maximize expected loss avoided minus action costs; $a_i$ binary, $\sum_i \text{patch\_cost}_i a_i\le$ shared budget \\
Stock Portfolio & You read short social-media posts about one publicly traded company and summarize directional pressure and company facts that may inform a predictor of the stock's next-day excess return. Use only the provided posts, not outside knowledge, and never supply a price, a date, a company or an event the posts do not state. & \texttt{company\_news\_direction}, \texttt{analyst\_rating\_change}, \texttt{stock\_sentiment}, \texttt{upcoming\_event\_mentioned}, \texttt{market\_or\_sector\_tone}, \texttt{target\_specific\_share}, \texttt{confidence} & \texttt{mean\_variance\_portfolio}: maximize expected return minus risk aversion times covariance risk and turnover cost; $w_i\ge0$, $\sum_i w_i=1$, $w_i\le$ position limit \\
Fuel Purchase Timing & You extract decision-useful fuel-price signals from short market facts. Use only the provided text, not outside knowledge, and never supply a price, a date or an event the text does not state. & \texttt{evidence\_timing}, \texttt{crude\_oil\_price\_direction}, \texttt{supply\_tightness}, \texttt{demand\_strength}, \texttt{stated\_price\_outlook}, \texttt{price\_shock\_direction}, \texttt{confidence} & \texttt{threshold\_act\_wait}: minimize expected act-or-wait cost across items; $a_i$ binary, items decided independently \\
\bottomrule
\end{tabularx}
\end{table}

Each direct request sends one JSON input for an Inventory Planning event, a Fuel Purchase Timing week, or a product, CVE, or ticker-date. The model returns a probability in $[0,1]$ or three ordered quantiles per item. The evaluator rejects invalid values and crossed quantiles. OpenAI Batch receives an adapted schema, and the evaluator checks the original requirements. On Patch Prioritization, every direct forecast returns three quantiles in $[0,1]$, and the median serves as the listing probability. Every direct entry in Table~\ref{tab:main_results} uses the prediction-only prompt.

\FloatBarrier
\subsection{Statistical tests}
\label{app:inference_mechanics}

Every comparison is a paired difference (first method minus second) over $n_{\mathrm{pair}}$ units, where a unit is a seed on Inventory Planning and a test period on the other tasks. Paired method intervals use 10,000 bootstrap resamples and the 2.5th and 97.5th percentiles. The bootstrap draws seeds independently and test periods in circular blocks of three. Extraction accuracy uses 1,000 seed resamples, and the Patch Prioritization recall AUC uses 2,000 matched-pair resamples.

Each text-feature method is tested against the no-text baseline of the same predictor with a two-sided sign-flip test on the mean difference. The $p$-value is exact over all $2^{n_{\mathrm{pair}}}$ sign patterns for $n_{\mathrm{pair}}\le20$ and uses 100,000 random flips on Inventory Planning. Within each family of eleven comparisons (one task and predictor), Holm's method~\citep{holm1979simple} declares a difference significant when its $p_{\mathrm{Holm}}$ is below 0.05, which keeps the probability of any false finding in the family at or below 0.05. With $n_{\mathrm{pair}}=10$ test periods, the smallest $p_{\mathrm{Holm}}$ attainable is 0.021, and with $n_{\mathrm{pair}}=9$ it is 0.043. Prediction-loss differences, Dec minus Pred differences, and direct forecasts are reported without tests.

The sign-flip test assumes that each difference is symmetric about zero under the null hypothesis. Seeds are independent. The real-data sign-flip tests treat period differences as independent. Training windows can overlap, and adjacent outcomes can be dependent. The extent of training-window overlap varies by task and period.

\subsection{Outcome memory and contamination}
\label{app:recall_probe}
\label{app:contamination}

An LLM pretrained after the evaluation period may have seen the outcomes it is asked to forecast~\citep{lopezlira2025memorization,glasserman2023lookahead}. Inventory Planning text is synthetic, and TF--IDF and the no-text baseline use no pretrained model. Their inputs can still carry later information, as in the LLM-written Fuel Purchase Timing fact column. For pretrained methods on the other tasks, the size of any such effect is unknown.

The Gemma~4 pretraining cutoff is January 2025~\citep{google2026gemma4card}, before every Patch Prioritization test cohort. A recall test therefore used 500 older CVEs (January 2019 to November 2023): the 100 KEV CVEs with the most NVD references, 100 others listed within 365 days of publication, 100 others listed later, and 200 never-listed controls matched to the last two groups on severity, weakness type, and publication half-year. The Gemma-E2B model was asked to recover each CVE identifier and to state a listing probability under four prompts: the identifier with the description, the description inside an earlier extraction prompt, the description with vendor, product, version, and link tokens masked, and the description alone.

Without the identifier in the prompt, the model recovered at most two of the 100 most-referenced identifiers and none of the late-listed ones. Its stated probability did not separate the 200 listed CVEs from their 200 controls, with an AUC of 0.50 to 0.51 without the identifier and 0.513 [0.475, 0.554] with it. Of the 100 late-listed CVEs, 90 were listed before January 2025, so their listings were public before the pretraining cutoff.

\section{Additional results}
\label{app:results}

\subsection{Notes to the main results table}
\label{app:main_notes}

Retail Assortment rows with the linear predictor cap predictions at the training maximum. The prediction loss of Gemma-E2B-Direct on Retail Assortment comes from median forecasts at the upper bound of the output contract. Its table loss, which averages over test quarters and includes fallback forecasts, corresponds to a mean absolute error of about 12 million reviews.

Patch Prioritization Pred and Dec entries are means over the nine monthly cohorts, with Platt-calibrated Brier loss and a 1\% patch budget. With the linear predictor, Gemma-E2B-Pred and Gemma-E2B-Dec select different vulnerabilities in seven of the nine cohorts but capture the same catalogue-listed ones in every cohort, so their regret is equal. Direct probabilities are used without Platt calibration. KEV listings are rare (0.07\% to 0.22\% of vulnerabilities per month), so prediction loss is dominated by the base rate. As a result, the linear-predictor losses differ by less than 0.5\%, and regret separates the methods through the set of vulnerabilities chosen within the budget.

Direct entries use the fallback rules of Appendix~\ref{app:validity_fallback}. Gemma-E4B-Direct on Stock Portfolio falls back to the No-text forecast on most of its requests (Table~\ref{tab:validity}). Direct rows are not tested for significance.

\subsection{Prompts with and without optimization structure}
\label{app:dec_pred}

Table~\ref{tab:dec_pred} reports the regret difference between the two prompts for Gemma-E2B. Its intervals include zero on every task except Fuel Purchase Timing under the boosted predictor, where the Dec prompt raises regret.

\begingroup
\makeatletter
\renewenvironment{table}[1][]{\par\medskip\noindent\begin{minipage}{\linewidth}\def\@captype{table}\centering}{\end{minipage}\par\medskip}
\makeatother
\begin{table}[!ht]
\centering
\caption{Regret with the decision-aware extraction prompt (Dec) minus regret with the prediction-only prompt (Pred), both from Gemma-E2B, with 95\% paired intervals (Inventory: 32 seeds, other tasks: 9 to 10 test periods). Positive values mean Dec has the higher regret. Differences are in task regret units, with Portfolio multiplied by $10^{3}$.}
\label{tab:dec_pred}
\footnotesize
\begin{tabular}{@{}lrcrc@{}}
\toprule
 & \multicolumn{2}{c}{Linear predictor} & \multicolumn{2}{c}{Boosted predictor} \\
\cmidrule(lr){2-3} \cmidrule(lr){4-5}
Task & Difference & 95\% interval & Difference & 95\% interval \\
\midrule
Inventory & 0.0256 & [$-$0.416, 0.475] & 0.286 & [$-$0.481, 1.07] \\
Assortment & 0.0236 & [$-$0.0521, 0.102] & $-$0.0346 & [$-$0.067, 0.00413] \\
Patching & 0 & [0, 0] & $-$19.5 & [$-$97.6, 58.6] \\
Portfolio ($\times10^{3}$) & 0.3 & [$-$1.53, 1.85] & 1.52 & [$-$0.252, 4.29] \\
Fuel & 0.0097 & [$-$2.2, 2.03] & 2.91 & [0.228, 5.64] \\
\bottomrule
\end{tabular}
\end{table}

\endgroup

\FloatBarrier
\subsection{Output validity and fallback}
\label{app:validity_fallback}
\label{app:direct_details}

Direct forecasts that fail validation follow the fallback rule. The rule uses the linear No-text forecast, drawn from the same month on Patch Prioritization. On Retail Assortment, Gemma-E2B-Direct and Gemma-E4B-Direct replace the forecast for each product whose reply is invalid. Gemma-31B-Direct and GPT-6-Luna-Direct use family-level fallback. Neither model triggered that rule in the published Retail results. Invalid Gemma-E2B-Direct replies on Fuel Purchase Timing were requested once more, and all 58 failed again and fell back. On Retail Assortment, an invalid Gemma-E2B extraction reply sends every product in its family to the No-text forecast under both predictors. Families with an invalid training reply are removed from training. The invalid test replies of Gemma-E2B-Pred affect 23 families, and those of Gemma-E2B-Dec affect 18. For each LLM entry in Table~\ref{tab:main_results}, Table~\ref{tab:validity} reports the share of test forecasts that use the model's own output.

\begin{table}[!ht]
\caption{Share of test forecasts that use the model's own output for every LLM entry of Table~\ref{tab:main_results}, with the number of fallbacks and the total in parentheses. Totals count test instances on Inventory Planning (128 per seed over 32 seeds), test products on Retail Assortment, test vulnerabilities on Patch Prioritization, test requests on Stock Portfolio (one stock on one date), and test weeks over the 10 blocks on Fuel Purchase Timing. A test extraction that fails parsing or validation takes the No-text forecast of the same predictor on Inventory Planning and Retail Assortment and neutral default features on Patch Prioritization. A failed direct forecast takes the linear No-text forecast. On Retail Assortment, a failed extraction replaces the whole product family under either predictor, so the Gemma-E2B-Pred and Gemma-E2B-Dec entries exceed their invalid replies. On Retail Assortment, Gemma-E2B-Direct and Gemma-E4B-Direct replace the forecast for each product whose reply is invalid. Gemma-31B-Direct and GPT-6-Luna-Direct use family-level fallback. Neither model triggered that rule in the published Retail results.}
\label{tab:validity}
\centering
\footnotesize
\setlength{\tabcolsep}{3pt}
\resizebox{\linewidth}{!}{%
\begin{tabular}{@{}lccccc@{}}
\toprule
Method & Inventory & Assortment & Patching & Portfolio & Fuel \\
\midrule
Gemma-E2B-Pred & 100\% (0 / 4,096) & 90.4\% (690 / 7,210) & 99.6\% (155 / 37,030) & 100\% (0 / 116) & 100\% (0 / 263) \\
Gemma-E2B-Dec & 100\% (0 / 4,096) & 92.8\% (521 / 7,210) & 99.1\% (345 / 37,030) & 100\% (0 / 116) & 100\% (0 / 263) \\
Gemma-E2B-Direct & 55.9\% (1,807 / 4,096) & 88.6\% (820 / 7,210) & $>$99.9\% (12 / 37,030) & 81.9\% (21 / 116) & 77.9\% (58 / 263) \\
\addlinespace
Gemma-E4B-Pred & 100\% (0 / 4,096) & 100\% (0 / 7,210) & 100\% (0 / 37,030) & 100\% (0 / 116) & 100\% (0 / 263) \\
Gemma-E4B-Dec & 100\% (0 / 4,096) & 100\% (0 / 7,210) & 100\% (0 / 37,030) & 100\% (0 / 116) & 100\% (0 / 263) \\
Gemma-E4B-Direct & 97.6\% (99 / 4,096) & 97.8\% (157 / 7,210) & 100\% (0 / 37,030) & 31.0\% (80 / 116) & 99.6\% (1 / 263) \\
\addlinespace
Gemma-31B-Pred & 100\% (0 / 4,096) & 100\% (0 / 7,210) & 99.6\% (140 / 37,030) & 100\% (0 / 116) & 100\% (0 / 263) \\
Gemma-31B-Dec & 99.5\% (21 / 4,096) & 100\% (0 / 7,210) & 98.7\% (481 / 37,030) & 100\% (0 / 116) & 100\% (0 / 263) \\
Gemma-31B-Direct & 99.5\% (20 / 4,096) & 100\% (0 / 7,210) & 100\% (0 / 37,030) & 100\% (0 / 116) & 100\% (0 / 263) \\
\addlinespace
GPT-6-Luna-Pred & 100\% (0 / 4,096) & 100\% (0 / 7,210) & 100\% (0 / 37,030) & 100\% (0 / 116) & 100\% (0 / 263) \\
GPT-6-Luna-Dec & 100\% (0 / 4,096) & 100\% (0 / 7,210) & 100\% (0 / 37,030) & 100\% (0 / 116) & 100\% (0 / 263) \\
GPT-6-Luna-Direct & 99.6\% (15 / 4,096) & 100\% (0 / 7,210) & $>$99.9\% (1 / 37,030) & 100\% (0 / 116) & 98.1\% (5 / 263) \\
\bottomrule
\end{tabular}}
\end{table}

\FloatBarrier
\subsection{Inventory Planning positive control}
\label{app:positive_control}

The rule-based parser fills ten fields that cover the quantities of the LLM schema (demand level, trend, volatility, event type, the four category effects, supply risk, and a confidence field equal to 0), using a vocabulary built from the generator's sentence banks. When documents disagree, the field's home document wins (the level brief for demand, trend, events, and categories, and the risk brief for volatility and supply). The ground-truth extraction adds 13 features covering brief presence, separate conflict flags and alternative codes for demand and volatility, counts of conflicts and reads from the other brief, and bins for supply risk and the four category effects.

\begin{table}[!ht]
\centering
\small
\caption{Inventory Planning: shuffled-text control for the ground-truth extraction (32 seeds). The shuffled features give each instance the ground-truth fields of another instance in the same seed and split, and the predictor is retrained on them (mean of five permutations per seed). Entries are differences in mean test regret with 95\% intervals over seeds. The last row gives in parentheses the number of seeds on which the ground-truth extraction has lower regret than its shuffled version. This analysis lies outside the Holm families.}
\label{tab:inventory_shuffle}
\begin{tabular}{lcc}
\toprule
Difference in regret & Linear & Boosted \\
\midrule
Ground-truth extraction $-$ no text & $+3.84$ {\footnotesize[2.68, 5.04]} & $-13.29$ {\footnotesize[$-$14.41, $-$12.25]} \\
Shuffled ground truth $-$ no text & $+0.84$ {\footnotesize[0.31, 1.36]} & $+0.34$ {\footnotesize[$-$0.02, 0.70]} \\
Ground-truth extraction $-$ shuffled & $+3.00$ {\footnotesize[1.79, 4.22]} (5/32) & $-13.64$ {\footnotesize[$-$14.79, $-$12.57]} (32/32) \\
\bottomrule
\end{tabular}
\end{table}

The shuffle control permutes event-level feature vectors within each seed and data split, so that every event receives another event's vector, and retrains the predictor for each of five permutations per seed. Table~\ref{tab:inventory_shuffle} gives its results. Under the boosted predictor, the shuffled features change regret by less than 1\% of the no-text level, and the ground-truth extraction beats them on every seed. Under the linear predictor, the shuffled features raise regret slightly, and the ground-truth extraction raises it further.

A held-out confirmation on 32 further seeds, drawn at random outside 7 to 38 and listed in the code supplement, tested the prespecified hypothesis that the ground-truth extraction lowers regret by more than 6.4 (about 0.5\% of the reference profit per event). Under boosted trees, it lowers regret by 13.6 [12.2, 15.1] (one-sided $p=10^{-4}$, below the Holm threshold of 0.0083 for the six planned tests), and under the linear predictor it raises regret by 4.4 [3.0, 5.8], the same pattern as on the first 32 seeds. The other four planned tests are inconclusive because one held-out seed lacks the earlier-schema Gemma-E2B extraction.

\FloatBarrier
\subsection{Differences from the no-text baseline}
\label{app:stats}

Table~\ref{tab:app_paired_d} gives the mean, 95\% interval, and corrected $p$-value behind each text-feature-method point of Figure~\ref{fig:forest}.

\begin{table}[!ht]
\centering
\footnotesize
\setlength{\tabcolsep}{2pt}
\caption{Paired regret differences from the no-text baseline of the same predictor (method minus No-text, lower is better), with 95\% bootstrap intervals and two-sided sign-flip $p$-values corrected by Holm's method within each task and predictor. Bold marks $p_{\mathrm{Holm}}<0.05$. Portfolio means and intervals are multiplied by $10^{3}$. Appendix~\ref{app:inference_mechanics} gives the test, the correction, and the resampling settings.}
\label{tab:app_paired_d}
\begin{adjustbox}{max width=\linewidth, max totalheight=0.84\textheight}
\begin{tabular}{llrcrrcr}
\toprule
 & & \multicolumn{3}{c}{Linear predictor} & \multicolumn{3}{c}{Boosted predictor} \\
\cmidrule(lr){3-5} \cmidrule(lr){6-8}
Task & Method$-$No-text & Mean & 95\% CI & $p_{\mathrm{Holm}}$ & Mean & 95\% CI & $p_{\mathrm{Holm}}$ \\
\midrule
Inventory & TF--IDF & 19.7 & [16.7, 22.7] & \textbf{$<$0.001} & 2.25 & [1.3, 3.19] & \textbf{$<$0.001} \\
 & Granite-Emb & 15.9 & [13.8, 18.1] & \textbf{$<$0.001} & 3.23 & [2.41, 4.05] & \textbf{$<$0.001} \\
 & EmbeddingGemma & 31.5 & [28.8, 34.5] & \textbf{$<$0.001} & 3.18 & [2.37, 3.98] & \textbf{$<$0.001} \\
 & Gemma-E2B-Pred & 1.65 & [0.748, 2.52] & \textbf{0.002} & $-$4.51 & [$-$5.57, $-$3.48] & \textbf{$<$0.001} \\
 & Gemma-E2B-Dec & 1.68 & [0.626, 2.69] & \textbf{0.004} & $-$4.22 & [$-$5.06, $-$3.36] & \textbf{$<$0.001} \\
 & Gemma-E4B-Pred & 2.65 & [1.69, 3.57] & \textbf{$<$0.001} & $-$5.97 & [$-$7.1, $-$4.91] & \textbf{$<$0.001} \\
 & Gemma-E4B-Dec & 2.48 & [1.48, 3.45] & \textbf{$<$0.001} & $-$5.69 & [$-$6.87, $-$4.6] & \textbf{$<$0.001} \\
 & Gemma-31B-Pred & 2.99 & [2.1, 3.89] & \textbf{$<$0.001} & $-$11.8 & [$-$13.1, $-$10.7] & \textbf{$<$0.001} \\
 & Gemma-31B-Dec & 3.34 & [2.36, 4.32] & \textbf{$<$0.001} & $-$12.3 & [$-$13.7, $-$11] & \textbf{$<$0.001} \\
 & GPT-6-Luna-Pred & 2.99 & [1.9, 4.13] & \textbf{$<$0.001} & $-$11.8 & [$-$13.3, $-$10.5] & \textbf{$<$0.001} \\
 & GPT-6-Luna-Dec & 2.98 & [1.96, 4.01] & \textbf{$<$0.001} & $-$12.1 & [$-$13.5, $-$10.8] & \textbf{$<$0.001} \\
\midrule
Assortment & TF--IDF & 0.0667 & [$-$0.0154, 0.149] & 1.00 & $-$0.0545 & [$-$0.0966, $-$0.0179] & 1.00 \\
 & Granite-Emb & 0.232 & [0.13, 0.334] & 0.064 & $-$0.0232 & [$-$0.0705, 0.0159] & 1.00 \\
 & EmbeddingGemma & 0.637 & [0.141, 1.19] & 0.51 & 0.0633 & [$-$0.0214, 0.146] & 1.00 \\
 & Gemma-E2B-Pred & 0.0161 & [$-$0.0473, 0.0798] & 1.00 & 0.0367 & [$-$0.0184, 0.0924] & 1.00 \\
 & Gemma-E2B-Dec & 0.0397 & [$-$0.0615, 0.161] & 1.00 & 0.00209 & [$-$0.0388, 0.0388] & 1.00 \\
 & Gemma-E4B-Pred & $-$0.0668 & [$-$0.166, 0.0413] & 1.00 & $-$0.00322 & [$-$0.0532, 0.0522] & 1.00 \\
 & Gemma-E4B-Dec & $-$0.0931 & [$-$0.178, $-$0.00483] & 1.00 & 0.014 & [$-$0.0365, 0.0691] & 1.00 \\
 & Gemma-31B-Pred & $-$0.132 & [$-$0.261, $-$0.0159] & 1.00 & $-$0.00895 & [$-$0.0403, 0.0224] & 1.00 \\
 & Gemma-31B-Dec & $-$0.141 & [$-$0.275, $-$0.00168] & 1.00 & $-$0.0303 & [$-$0.069, 0.0106] & 1.00 \\
 & GPT-6-Luna-Pred & $-$0.0778 & [$-$0.219, 0.049] & 1.00 & $-$0.00487 & [$-$0.051, 0.0386] & 1.00 \\
 & GPT-6-Luna-Dec & $-$0.0866 & [$-$0.208, 0.0188] & 1.00 & $-$0.0192 & [$-$0.0846, 0.0426] & 1.00 \\
\midrule
Patching & TF--IDF & $-$115 & [$-$230, $-$18.7] & 1.00 & $-$18.1 & [$-$96.7, 99.2] & 1.00 \\
 & Granite-Emb & $-$58.1 & [$-$117, 20.6] & 1.00 & $-$65.1 & [$-$99.8, $-$23.6] & 1.00 \\
 & EmbeddingGemma & $-$95.8 & [$-$230, 0.792] & 1.00 & $-$50.8 & [$-$158, 43] & 1.00 \\
 & Gemma-E2B-Pred & $-$97.6 & [$-$137, $-$58.6] & 0.69 & $-$68.9 & [$-$136, $-$11.6] & 1.00 \\
 & Gemma-E2B-Dec & $-$97.6 & [$-$137, $-$58.6] & 0.69 & $-$88.4 & [$-$214, 7.65] & 1.00 \\
 & Gemma-E4B-Pred & $-$49.1 & [$-$108, 0.792] & 1.00 & $-$69.1 & [$-$156, $-$1.58] & 1.00 \\
 & Gemma-E4B-Dec & 0.528 & [$-$78.1, 118] & 1.00 & $-$49.3 & [$-$128, 38] & 1.00 \\
 & Gemma-31B-Pred & $-$29.3 & [$-$118, 60.2] & 1.00 & $-$68.9 & [$-$136, $-$10] & 1.00 \\
 & Gemma-31B-Dec & $-$29.3 & [$-$118, 60.2] & 1.00 & $-$68.9 & [$-$136, $-$10] & 1.00 \\
 & GPT-6-Luna-Pred & $-$9.76 & [$-$88.4, 99.2] & 1.00 & $-$88.4 & [$-$176, 0.528] & 1.00 \\
 & GPT-6-Luna-Dec & $-$38.5 & [$-$137, 59.6] & 1.00 & $-$88.4 & [$-$176, 0.528] & 1.00 \\
\midrule
Portfolio & TF--IDF & 1.52 & [$-$0.474, 4.36] & 1.00 & 0.633 & [$-$0.277, 1.43] & 1.00 \\
 & Granite-Emb & 0.0108 & [$-$2.2, 2.25] & 1.00 & $-$0.554 & [$-$1.43, 0.329] & 1.00 \\
 & EmbeddingGemma & $-$1.16 & [$-$3.96, 2.57] & 1.00 & 1.71 & [0.409, 3.04] & 1.00 \\
 & Gemma-E2B-Pred & $-$0.163 & [$-$1.87, 1.68] & 1.00 & $-$0.127 & [$-$1.48, 0.942] & 1.00 \\
 & Gemma-E2B-Dec & 0.136 & [$-$0.632, 0.996] & 1.00 & 1.39 & [0.197, 3.02] & 1.00 \\
 & Gemma-E4B-Pred & $-$0.0649 & [$-$2.17, 2.09] & 1.00 & 0.695 & [$-$0.0544, 1.42] & 1.00 \\
 & Gemma-E4B-Dec & 0.324 & [$-$2.44, 3.98] & 1.00 & 0.303 & [$-$0.593, 1.16] & 1.00 \\
 & Gemma-31B-Pred & 0.0557 & [$-$0.549, 0.756] & 1.00 & 1.15 & [$-$0.0992, 2.82] & 1.00 \\
 & Gemma-31B-Dec & $-$0.94 & [$-$2.52, 0.427] & 1.00 & 0.794 & [0.0572, 1.53] & 1.00 \\
 & GPT-6-Luna-Pred & $-$0.457 & [$-$1.86, 0.825] & 1.00 & 0.66 & [$-$0.412, 1.69] & 1.00 \\
 & GPT-6-Luna-Dec & 1.57 & [$-$1.2, 4.69] & 1.00 & 0.264 & [$-$0.469, 1.07] & 1.00 \\
\midrule
Fuel & TF--IDF & 12.7 & [7.31, 17.3] & 0.13 & 0.188 & [$-$6.41, 5.11] & 1.00 \\
 & Granite-Emb & 8.35 & [2.96, 13.6] & 0.77 & $-$4.85 & [$-$15.1, 5.05] & 1.00 \\
 & EmbeddingGemma & 10.5 & [5.04, 16.1] & 0.35 & $-$3.39 & [$-$14.4, 6.2] & 1.00 \\
 & Gemma-E2B-Pred & 0.711 & [$-$0.571, 1.98] & 1.00 & 0.512 & [$-$4.29, 5.33] & 1.00 \\
 & Gemma-E2B-Dec & 0.721 & [$-$1.63, 3.26] & 1.00 & 3.42 & [0.79, 6.68] & 0.26 \\
 & Gemma-E4B-Pred & $-$0.646 & [$-$1.95, 0.742] & 1.00 & $-$1.13 & [$-$7.27, 3.91] & 1.00 \\
 & Gemma-E4B-Dec & $-$0.387 & [$-$1.73, 1.24] & 1.00 & 1.81 & [$-$1.82, 5.82] & 1.00 \\
 & Gemma-31B-Pred & 0.158 & [$-$2.5, 2.41] & 1.00 & 0.218 & [$-$1.38, 1.98] & 1.00 \\
 & Gemma-31B-Dec & 0.223 & [$-$2.07, 2.3] & 1.00 & $-$0.567 & [$-$1.7, 0.531] & 1.00 \\
 & GPT-6-Luna-Pred & $-$1.54 & [$-$4.13, 1.54] & 1.00 & $-$0.888 & [$-$3.49, 2.19] & 1.00 \\
 & GPT-6-Luna-Dec & $-$1.36 & [$-$4.01, 1.27] & 1.00 & 1.33 & [$-$0.298, 3.53] & 1.00 \\
\bottomrule
\end{tabular}
\end{adjustbox}
\end{table}

\FloatBarrier

\end{document}